\documentclass[sigconf,nonacm]{acm/aamas}
\DisableLigatures[q]{encoding=T1}

\usepackage{tcolorbox}
\usepackage{amsthm,mathtools,bm}
\usepackage{graphicx}
\usepackage{booktabs,multirow,array,tabularx}
\usepackage{enumitem}
\usepackage{algorithm}
\usepackage{algpseudocode}
\makeatletter
\renewcommand{\theHALG@line}{\thealgorithm.\arabic{ALG@line}}
\makeatother
\usepackage{placeins}
\usepackage{tikz}
\usetikzlibrary{positioning,arrows.meta}
\newtheorem{definition}{Definition}
\newtheorem{assumption}{Assumption}
\newtheorem{proposition}{Proposition}
\newtheorem{theorem}{Theorem}
\newtheorem{corollary}{Corollary}
\newtheorem{lemma}{Lemma}
\newtheorem{fact}{Fact}
\theoremstyle{remark}

\usepackage[nameinlink,capitalise]{cleveref}
\crefname{assumption}{Assumption}{Assumptions}
\Crefname{assumption}{Assumption}{Assumptions}
\crefname{fact}{Fact}{Facts}
\Crefname{fact}{Fact}{Facts}
\crefname{proposition}{Proposition}{Propositions}
\Crefname{proposition}{Proposition}{Propositions}

\DeclareMathOperator{\MI}{I}

\newcommand{\indep}{\perp\!\!\!\perp}
\newcommand{\set}[1]{\left\{ #1 \right\}}

\setcopyright{none}
\acmConference{arXiv preprint}{2026}{}{}
\copyrightyear{2026}
\acmYear{2026}
\acmDOI{}
\acmISBN{}

\begin{document}

\title{Surface, Pairwise, or Joint: When to Escalate Context
Selection under Reducible Uncertainty}

\author{Guoquan Qi}
\affiliation{\institution{Institute of Automation, Chinese Academy of Sciences}\city{}\country{}}
\email{guoquan.qi@ia.ac.cn}

\author{Zhilin He}
\affiliation{\institution{Carnegie Mellon University}\city{}\country{}}
\email{hectorh@andrew.cmu.edu}

\author{Hongming Zhang}
\affiliation{\institution{Institute of Automation, Chinese Academy of Sciences}\city{}\country{}}
\email{hongming.zhang@ia.ac.cn}

\author{Bo Xu}
\affiliation{\institution{Institute of Automation, Chinese Academy of Sciences}\city{}\country{}}
\email{boxu@ia.ac.cn}
\authornote{Corresponding author.}

\begin{abstract}
When a language agent's history exceeds its context budget, selecting what to retain is challenging because message-level scores can favor repeated information, while pairwise
values can miss redundancy that emerges only across larger sets. Existing methods retrieve memories using recency, importance, and relevance, page information between active context and external memory, and link memory notes. However, they remain limited in certifying whether a fixed-size selection preserves task information carried jointly across messages. We introduce Certified Escalation (CE), which uses a certificate to establish when a fixed-size selection maximizes retained task information. We first characterize a hierarchy of surface, pairwise, and joint queries that guides CE to detect redundancy through pairwise comparisons, check representatives with a joint certificate, and trigger a targeted audit upon rejection. Under exact queries, acceptance guarantees optimality for monotone submodular objectives, while auditing recovers an optimum on the analyzed recap and disjoint copy-plus-recap families. With prompted judges, the same check provides a practical stopping test for language agents. We further separate selection omission from compression loss under a shared word budget, showing why compression alone cannot recover information lost during selection. Across controlled tasks and agent benchmarks, CE improves answer accuracy and evidence retention over query-agnostic compression.
\end{abstract}


\maketitle

\section{Introduction}
\label{sec:intro}

\begin{figure*}[t]
\centering
\includegraphics[width=0.88\textwidth]{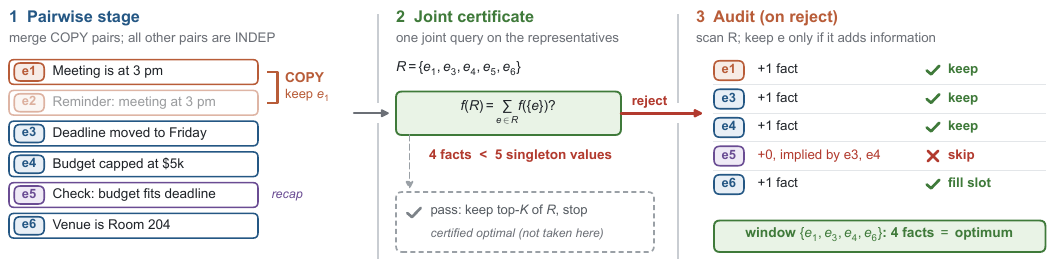}
\caption{\textbf{Certified Escalation on a running example} ($K{=}4$).
(1)~Pairwise values mark $e_1,e_2$ as COPY (two statements of one
meeting time) and every other pair as INDEP, so CE keeps one
representative per block. (2)~One joint query tests whether the
representatives $R$ are additive. Message $e_5$ is a consistency check
(reporting agreement) between $e_3$ and $e_4$, so $R$ carries four facts
against five singleton values and the certificate rejects (without $e_5$,
it would pass and CE would stop). (3)~The audit keeps a message only if it
adds information, so it skips $e_5$ and fills the freed slot with the
private fact~$e_6$.}
\Description{Three panels. Panel 1 lists six candidate messages; a bracket marks the first two as COPY and keeps e1. Panel 2 shows the representative set R and the joint test f(R) equals the sum of singleton values, which fails because the set holds 4 facts against 5 singleton values; a dashed, untaken branch says that a pass would keep the top K representatives and stop. Panel 3 scans e1, e3, e4, e5, e6: e1, e3, e4 add one fact each and are kept, e5 adds nothing and is skipped, e6 fills the slot, giving an optimal window of four facts.}
\label{fig:ce-architecture}
\vspace{-0.2cm}
\end{figure*}

Large Language Model (LLM) agent teams and long-lived assistants
accumulate histories
that can exceed the context available for the next decision
\citep{guo2024large,zhang2025survey}.
Selection is challenging because a message's value depends on what
else is retained \citep{nemhauser1978submodular,krauseguestrin2005uai}:
relevant restatements or consistency checks can crowd out unique evidence.
Inspecting these relations incurs additional cost.
A coordinator must therefore decide both what to retain and how much
relational evidence to gather before committing the next context.

Existing works organize and recover candidate evidence
through retrieval, external memory management, structured notes,
and the integration of memory with reasoning
\citep{park2023generative,zhong2024memorybank,packer2023memgpt,
sumers2024coala,xu2025amem,zhou2025mem1}.
Evidence use is sensitive to distractors and prompt position
\citep{liu2024lost,shi2023distraction}, while LongMemEval measures
retention across long interactions \citep{wu2025longmemeval}.
However, organizing relevant memories does not by itself certify
that a bounded selection maximizes retained task information.
What remains is which bounded window is best, given only the
relations inspected so far.
Further queries narrow that uncertainty without observing the task
state.
The values those queries read have diminishing returns when a
repeated or implied fact adds less after related messages are already
kept, and submodular optimization is the framework for that case.
With full access to set values, greedy selection achieves a
$(1-1/e)$ approximation guarantee
\citep{nemhauser1978submodular,krauseguestrin2005uai},
while sample access and adaptive queries limit what can be guaranteed
\citep{balkanski2017limitations,balkanski2018adaptive}. Downie et al.\ characterize the limits of
low-order access and develop pairwise selection algorithms.
Pairwise evidence can identify repeated information but miss
higher-order redundancy \citep{downie2023tac}. Suppose $A$ and $B$ are
two independent facts, and $C$ reports their parity (for example, a
consistency check on whether $A$ and $B$ agree). Each pair is additive,
yet $C$ adds nothing once $A$ and $B$ are both kept.
Joint queries can expose this dependence, but evaluating every
feasible window would be costly.

This selection problem becomes more consequential when chosen
messages are compressed into the next context \citep{xu2024recomp}.
A compressor operating only on those messages cannot increase
the task information they contain
\citep{cover2006elements}.
Before this handoff, the coordinator can still inspect message
relations and revise the window.
The central decision is therefore whether the available evidence
is sufficient to commit the selection or whether to inspect further:
\vspace{-0.1cm}
\begin{tcolorbox}[top=1pt, bottom=1pt, left=0pt, right=0pt]
\begin{center}
\textit{Do we have enough relational evidence to commit to the
most informative window within the context budget?}
\end{center}
\end{tcolorbox}
\vspace{-0.1cm}
To address this question, we introduce \emph{Certified Escalation}
(CE), a context selector that gathers evidence about message relations
within a retrieved candidate pool
(\cref{fig:ce-architecture}).
CE uses progressively richer queries to construct a bounded window,
check a sufficient stopping condition, and audit selections that
remain uncertified.
We establish guarantees under exact set-value access and evaluate
prompted-judge implementations through evidence retention,
downstream answer accuracy, and query cost.
Our main contributions are as follows:
\begin{itemize}[leftmargin=*,itemsep=1pt,topsep=1pt]
\item \textbf{An Instance-Level Stopping Certificate.}
  For any normalized monotone submodular objective with exact
  query access, we prove that one additional joint query over the full
  representative pool obtained from a valid pairwise COPY/INDEP
  partition suffices to certify optimality under a $K$-message
  budget (\cref{sec:method}).
\item \textbf{Access Limits and Audit Guarantees.}
  We construct mutual-information instances on which deterministic
  surface-only selection retains at most $1/K$ of the optimum, and for
  every randomized pairwise-only selector there is an instance with
  expected ratio $O(\log K/K)$.
  The audit uses at most $n$ additional nested-set
  queries and recovers the optimum on the analyzed recap menus
  and their disjoint combinations with copy blocks and independent
  private facts, where $n$ is the candidate-pool size
  (\cref{sec:formalization,sec:method}).
\item \textbf{Selection Before Compression.}
  We separate selection omission from compression loss and
  evaluate CE through exact-oracle tests, controlled agent
  histories, and LongMemEval-S, reporting evidence retention,
  answer accuracy, and query cost under matched summary budgets
  (\cref{sec:experiments}).
  On a $200$-item LongMemEval-S subset, CE improves
  accuracy from $0.775$ to $0.840$ over a retrieval-and-summary
  control with the same window size and summary budget.
\end{itemize}

\vspace{-0.2cm}
\section{Related Work}
\label{sec:related}
\label{sec:query-limited}

\quad \textbf{Agent Memory and Context Construction.}
LLM agents retrieve experiences using recency, importance,
and relevance \citep{park2023generative}, while MemoryBank updates
memory strength through forgetting and reinforcement
\citep{zhong2024memorybank}.
MemGPT manages transfers between active context and external memory,
and Cognitive Architectures for Language Agents (CoALA) organizes
memory components within an agent architecture
\citep{packer2023memgpt,sumers2024coala}.
Agentic Memory (A-Mem) links and revises structured notes, Mem0 extracts and
consolidates conversational facts, MEM1 learns compact state
updates that integrate memory with reasoning, and coarse-to-fine
grounded memory extracts actionable tips from experiences for planning
\citep{xu2025amem,chhikara2025mem0,zhou2025mem1,yang2025cfgm}.
Long-context diagnostics assess evidence use under prompt position
and distractors \citep{liu2024lost,shi2023distraction}, and
LongMemEval measures retention across interaction histories
\citep{wu2025longmemeval}.
While these approaches manage persistent memory, CE seeks to certify
the most informative fixed-size window from retrieved candidates
under exact queries before compression.

\textbf{Submodular Selection with Access Limits.}
Classical value-oracle methods compare conditional marginal gains,
with adaptive, matroid, and distributed formulations addressing
sequential observations, resource constraints, and coordination
\citep{nemhauser1978submodular,fisher1978submodular,
golovin2011adaptive,calinescu2011matroid,
singh2009jair,corah2019auton}.
Conditional independence supports submodular mutual-information
objectives in sensor placement
\citep{krauseguestrin2005uai,krause2008near}.
Other studies examine query complexity, sampling and adaptivity
\citep{nemhauser1978best,badanidiyuru2014fast,
balkanski2017limitations,balkanski2018adaptive},
noisy values and approximately submodular objectives
\citep{singla2016noisy,hassidimsinger2017,horel2016approximately},
or feedback-driven set cover \citep{guillory2010interactive}.
Closest to CE, Downie et al.\ use pairwise values to approximate
marginal gains, establish low-order access limits, and derive
post-hoc performance bounds under supermodularity of conditioning
\citep{downie2023tac}.
In contrast, CE checks additivity of the full representative pool
from a valid COPY/INDEP partition with one additional joint query:
acceptance certifies optimality under exact normalized monotone
submodular values, while rejection triggers an audit optimal on
the analyzed recap menus and their disjoint combinations with
copies and private facts.

\vspace{-0.3cm}
\section{Problem and Limits of Cheap Queries}
\label{sec:formalization}

\subsection{Setup}
\label{sec:setup}

To compare candidate windows, we need one quantity that says how much a
window tells the next agent about its task. Let $E$ be the candidate
messages already written to the transcript, $X$ the task state,
$\Theta$ the current goal, and $Z=(X,\Theta)$ their joint latent state.
Let $Y_e$ be the content of message $e$. In a team, $E$ pools messages
written by several teammates and tools, and the window is the shared
context that the coordinator commits for the next acting agent, so
redundancy arises whenever agents restate, confirm, or recap one
another. We score a window
$S\subseteq E$ by the mutual information between the task and the
messages it keeps,
{%
\setlength{\abovedisplayskip}{2.5pt}
\setlength{\belowdisplayskip}{2.5pt}
\setlength{\abovedisplayshortskip}{1.5pt}
\setlength{\belowdisplayshortskip}{1.5pt}
\begin{equation}
  f(S)=I(Z{;}Y_S), \qquad
  \mathcal{F}=\{S\subseteq E: |S|\le K\}.
  \label{eq:set-function}
\end{equation}
}%
Here $\mathcal{F}$ is the family of feasible windows. In words, $f(S)$
is how much the kept messages reveal about the task state and the
current goal. The score counts evidence about the task and ignores
wording, since two differently worded messages may reveal the same
commitment while similar wording may encode a genuine update.

Our guarantees use one structural assumption, which treats each message
as a separate noisy report about $Z$.
\begin{assumption}[Conditional independence]
\label{ass:ci}
For every subset $S\subseteq E$,
$p(y_S\mid Z,S)=\prod_{e\in S}p(y_e\mid Z,e)$.
\end{assumption}
Two consequences matter later. Adding a message never lowers $f$, so $f(\emptyset)=0$ and
$f$ is monotone. A message also adds less once other messages have
already reported part of the same fact, so $f$ is submodular
\citep{krauseguestrin2005uai}. These two properties are exactly the
conditions under which a joint check can certify a window, and
\cref{ass:ci} is the model in which they are proved.
The language-agent studies test whether the selection rule justified
by this model retains task evidence when a prompted judge supplies the
queries.

The marginal value $\Delta(e\mid S)=f(S\cup\{e\})-f(S)$ is the new task
information that $e$ adds once $S$ is known. The rest of the section
asks what can be certified about this overlap without scoring every
feasible window.

\textbf{Access Levels.}
A selector never sees $f$ itself. What it learns about $f$ depends on
which queries it can afford, and we distinguish three levels
(\cref{tab:access}). A surface selector receives the candidate set, the
budget, and a fixed per-message record
$\mathcal D=(E,K,\{\phi_e,s_e\}_{e\in E})$, where $\phi_e$ may contain
the text, timestamp, span, or any other item-level feature and $s_e$ is
an optional singleton score. It may compare records but may not query
$f$ on any set of two or more messages. A pairwise-value oracle adds
exact values $f(\{e,e'\})$ for every pair, and joint access can query
$f(S)$ for a proposed set $S$. The levels differ in how much task
information the selector can query, so span overlap and embedding
cosine remain surface features, whatever heuristic computes them.

Each query eliminates candidate objectives that are inconsistent with
the observed answer. Many objectives can still agree with every answer
received so far, because the unqueried sets may hide different
dependencies.
The selector may stop once every remaining objective ranks its window
as best. Each new query rules some of those objectives out. We call
this uncertainty reducible.
\begin{definition}[Reducible uncertainty]
\label{def:reducible}
Let $\mathcal{V}$ be the set of normalized monotone submodular
objectives that reproduce the information the selector has received: a
surface record, the values of $f$ on a queried family $\mathcal{Q}$, or
both. In plain terms, these are the scores that could still be the true
$f$: they match every answer so far, never fall when a message is
added, and give less credit to a fact already reported. This set is the
reducible uncertainty about $f$, as distinct from
uncertainty about the task state $Z$. The received information
certifies a window $S\in\mathcal{F}$ when $S$ is a maximizer over
$\mathcal{F}$ of every $g\in\mathcal{V}$. Several windows may attain
that maximum value.
\end{definition}
In \cref{thm:class-bound,thm:linear-downie} some remaining objective
still ranks another window higher, so the cheap evidence does not yet
certify the choice. Once the singleton values, the pair values, and one
joint value are in hand, the selector may stop if every remaining
objective ranks its window best. The rest of the section asks how far
each access level gets, beginning with the cheapest.

\begin{table}[t]
\captionsetup{position=bottom}
\centering
\small

\begin{tabularx}{\columnwidth}{@{}lXX@{}}
\toprule
Access & Can inspect & Cannot inspect\\
\midrule
Surface & Per-item record and optional singleton score & $f(A)$ for $|A|\ge2$\\
Pairwise & Singleton and pair values & $f(A)$ for $|A|\ge3$\\
Joint & Values on queried candidate sets & Unqueried sets\\
\bottomrule
\end{tabularx}
\caption{Information available at each query level.}
\label{tab:access}
\vspace{-0.4cm}
\end{table}

\subsection{Surface Cues Cannot Identify Redundancy}
\label{sec:class-bound}

A surface selector sees one record per message, so it cannot tell two
transcripts apart when their records match. Consider two transcripts
with the same per-message records and singleton scores. In the first,
several selected messages paraphrase one commitment and the unselected
messages carry distinct private facts. In the second, every message
carries new information. Because the surface selector receives the same
input in both worlds, no item-level ranking can tell it which window
preserves more task information.
\begin{theorem}[Surface lower bound]
\label{thm:class-bound}
For every deterministic surface coordinator and every $K\ge2$, there
is a discrete instance with approximation ratio at most $1/K$ under
$|S|\le K$.
\end{theorem}
The construction gives every selected item the same latent bit and
places $K$ distinct private facts among the unselected items, so the
chosen window retains one bit while a feasible window retains $K$. The
supplement records the chain-rule argument and the indistinguishability
proof of this bound. Equal singleton scores
and disjoint text spans cannot certify distinct task value. The lower
bound applies to every deterministic surface coordinator, and ranking,
Jaccard filtering, and span coverage all attain it on the construction.
Random selection fares better here, although it still loses about half
of the private facts in expectation.
\begin{proposition}[Random selection on copies]
\label{prop:random-copy}
On the copy construction, uniform random selection has expected ratio
\begin{equation}
  \frac{\mathbb E[f(S_{\rm rand})]}{f(S_\star)}
  =\frac1K+\frac{K-1}{2K}.
\end{equation}
\end{proposition}
Here the candidate set contains $K$ restatements of bit $0$ and $K$
further items, of which one also reads bit $0$ and the remaining $K-1$
read distinct private bits. A uniform $K$-subset always contains a
bit-$0$ item and includes each private fact with probability $1/2$. A
single pair query, in contrast, separates a duplicate from a private
fact, which raises the question of whether pairwise answers can certify
a whole window.

\subsection{Pairwise Values Miss Higher-Order Dependence}
\label{sec:messages}

A pair query can show whether two messages repeat the same task fact or
contribute separately. We call the former COPY and the latter INDEP, and
we call intermediate gains PARTIAL.
\begin{definition}[Pairwise-value oracle]
\label{def:pairwise-value}
A pairwise-value oracle returns $f(\{e\})$ and $f(\{e,e'\})$ for
candidate messages. This differs from a text-similarity score or
observation-only dependence between $Y_e$ and $Y_{e'}$.
\end{definition}
\begin{equation}
\label{eq:pair-kind}
\begin{aligned}
\mathrm{COPY}&:\ f(\{e,e'\})=\max\{f(\{e\}),f(\{e'\})\},\\
\mathrm{INDEP}&:\ f(\{e,e'\})=f(\{e\})+f(\{e'\}),\\
\mathrm{PARTIAL}&:\ \text{otherwise}.
\end{aligned}
\end{equation}
These labels refer to task information about $Z$. An INDEP label says
that the information the pair carries about $Z$ is additive, not that
the strings are statistically independent. A PARTIAL pair represents
complementary but non-additive information, and CE does not merge such
pairs; it falls back to the audit. All three labels describe pairs only,
and none of them says whether the window as a whole is additive.

The consistency-check example of the introduction shows this gap in
words. To prove that the gap defeats every pairwise selector, we need a
version whose information can be computed exactly, and parity bits give
the smallest one. The parity construction is a minimal counterexample in
which every pair looks useful while the whole window is redundant. Take
two independent fair bits $A$ and $B$, and let a third message report
their exclusive or (XOR), $A\oplus B$. Any two of the messages reveal
both bits, so every pair is additive (INDEP), yet the third message adds
nothing once $A$ and $B$ are known, and all three together carry only two
bits. This is the consistency-check example in exact arithmetic: the
third message looks useful beside either of the other two, and it is
redundant only when all three are read together. In a team, such a recap
arises when one agent reports whether two teammates' reports agree. That
report is informative on its own and redundant once both reports are
kept.

The same pattern scales to larger menus. Start with $r$ independent bits
and let each recap report the XOR of a subset of them, encoded by a
binary mask $v_e$. A collection of recaps then reveals as many bits as
it has linearly independent masks over $\mathbb F_2$,
\begin{equation}
  f(S)=\operatorname{rank}_{\mathbb F_2}\{v_e:e\in S\}\,\ln2.
\end{equation}
Any two distinct nonzero masks are independent, so every pair reveals
two bits even more than $r$ recaps together reveal only $r$.
\begin{definition}[Pairwise-recap menu]
\label{def:linear-alarms}
The menu contains $K$ distinct nonzero parity items of rank $r$ and
$K-r$ independent private facts, under a cardinality-$K$ budget. Every
distinct pair has value $2\ln 2$, while all $K$ recaps together have
value $r\ln 2$.
\end{definition}

\begin{theorem}[Pairwise lower bound]
\label{thm:linear-downie}
For every deterministic pairwise-value coordinator and
$2\le r<K\le2^r-1$, there are two mutual-information instances under
\cref{ass:ci} with the same singleton and pair-value table, on one of
which its ratio is at most $r/K$. Hence pairwise-only selection has no
constant-factor guarantee independent of $K$.
\end{theorem}
Both instances are noiseless functions of independent fair bits, so
\cref{ass:ci} holds and $f$ is mutual information. Their tables agree,
so a deterministic coordinator returns the same window in both. In one
instance that window retains at most $r\ln 2$, against a feasible value
$K\ln 2$, while in the other every label reads a distinct private bit,
and no pair value tells the two instances apart.

\begin{proposition}[Randomized pairwise lower bound]
\label{prop:random-linear}
For every randomized pairwise-value coordinator and sufficiently large
$K$, there is a discrete instance on which its expected ratio is
$O(\log K/K)$.
\end{proposition}
A randomized rule returns a distribution over windows, so the private
bits cannot be hidden outside one fixed window. The supplement instead
hides them uniformly among labels that share the pair table, and the
choice $r=\lceil 2\log_2 K\rceil$ keeps the averaged ratio at
$O(\log K/K)$.

\begin{figure}[t]
\centering
\includegraphics[width=0.85\columnwidth]{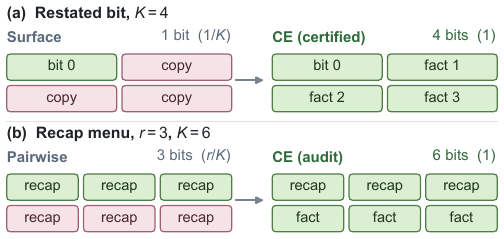}
\Description{Two rows of example windows. Row a, four slots: the surface window holds bit 0 and three copies, retaining 1 bit, ratio 1 over K; the certified window holds bit 0 and three distinct facts, retaining 4 bits, ratio 1. Row b, six slots with rank three: the pairwise window holds six recaps of which three are redundant, retaining 3 bits, ratio r over K; the audit window holds three independent recaps and three private facts, retaining 6 bits, ratio 1.}
\caption{\textbf{Separating windows.} (a)~A surface selector cannot tell
restatements of bit~0 from private facts and may keep a single bit,
whereas CE keeps four. (b)~On the rank-3 recap menu every pair of
recaps looks INDEP, so a pairwise selector may keep six recaps worth
three bits, while the audit keeps a basis and three private
facts. Green cells add task information given the window, and rose
cells are redundant.}
\label{fig:ratio-hierarchy}
\end{figure}

For a concrete case, take $r=3$ and $K=6$. Every recap is worth one bit
and every pair two bits, yet the six recaps together are worth only
three. Three independent recaps plus three private facts fill the window
with six bits, while a pairwise-only choice can retain just three
(\cref{fig:ratio-hierarchy}; green cells add information and rose cells
are redundant). Both bounds are tight: item ranking and span filters
attain $1/K$, and a pairwise-only rule attains $r/K$. They also say what a better
selector must do. Pair values are enough to remove copies, and recap
redundancy is visible only to a query on a larger set.
\Cref{sec:method} therefore uses pairwise values to merge copies and
then spends one joint query to decide whether that proposal is already
optimal.

\section{Certified Escalation}
\label{sec:method}

As the bounds of \cref{sec:formalization} suggest, CE uses pairs first
and pays for a joint query only to check their result. It sits between
retrieval and compression. A retriever narrows the history
to a query-relevant candidate pool $E$, CE queries relations only within
this pool, and a compressor then writes the selected evidence into the
next context. Below, $n=|E|$ denotes the size of this pool. CE has three
steps (\cref{fig:ce-architecture}). (1)~Pairwise values merge
restatements and propose one representative per block. (2)~One joint
query on the representatives decides whether the proposal is certified,
and CE stops if it is. (3)~Otherwise, a targeted audit rebuilds the
window from messages that still add information. The first and third
steps decide what to keep, and the certificate decides whether the
evidence gathered so far justifies stopping. The consistency-check
example follows the same steps. Two independent facts $A$ and $B$ and
their parity $C=A\oplus B$ form additive pairs, so no pair is COPY. The
joint check then sees that $C$ adds nothing once $A$ and $B$ are kept, so
the certificate rejects and the audit drops it.

\subsection{Propose, Certify, Or Audit}
\label{sec:ce-algorithm}

CE first drops items with zero singleton value. By monotonicity and
submodularity, such items add nothing to any larger set, and removing
them makes the COPY and INDEP tests unambiguous for the remaining
items. CE then labels each pair by \cref{eq:pair-kind}, groups messages
linked by COPY into connected components, and keeps one representative
of maximum singleton value per component. It treats the partition as
valid only when COPY pairs form cliques and messages in different blocks
are pairwise INDEP. If the partition is valid, CE spends one joint query
to ask whether the representatives add up,
\begin{equation}
 f(R)=\sum_{e\in R}f(\{e\}).
\end{equation}
If they do, CE keeps the $\min(K,|R|)$ highest-value representatives
and stops. If the partition is inconsistent or the check fails, CE
sends the representative set $R$ to the audit. Here $R$ contains one
maximum-singleton representative per COPY connected component;
\cref{prop:cert-sound} applies to valid partitions.

The first stage is exact when messages report independent latent facts
and several messages may restate the same fact. In that case the window
value is a weighted coverage objective, pairwise COPY labels recover
the duplicate groups, and one representative per group preserves each
fact.

\begin{theorem}[Copy recovery]
\label{thm:copy-exact}
When messages are noiseless sufficient statistics of independent latent
coordinates, pairwise COPY labels recover the duplicate blocks, and
the copy branch returns an optimal cardinality-$K$ window.
\end{theorem}

The certificate itself does not rely on this generative model, which is
what makes it useful beyond the copy case.

\begin{proposition}[Certificate soundness]
\label{prop:cert-sound}
For any normalized monotone submodular $f$ queried exactly, an accepted
copy certificate makes the selected representatives optimal under
$|S|\le K$.
\end{proposition}
One joint value is not a certificate on its own. After the pairwise
partition it is enough. If $f(\{e,r\})=f(\{r\})$, monotonicity and
submodularity imply that $e$ adds nothing to any set that already
contains $r$, so a feasible window can replace the other members of a
COPY block by the block's highest-value representative without losing
value. That window then has at most one item from each block, and its
value is at most the sum of those singleton values. If $R$ is additive,
the top-$K$ representatives meet this bound. In the XOR example, every
pair is INDEP but the joint value is only two bits, so the certificate
rejects and CE moves to the audit.

\begin{algorithm}[t]
\caption{Certified Escalation}
\label{alg:ce}
\begin{algorithmic}[1]
\Require Messages $E$, budget $K$
\Require Singleton, pair, and joint oracles
\State Drop zero-singleton items and classify all pairs
\State Form the maximum-singleton representative set $R$
\If{the partition is valid and $f(R)=\sum_{e\in R}f(\{e\})$}
  \State \Return the top-$\min(K,|R|)$ representatives
\EndIf
\State $U\gets\varnothing$, scan the top-$K$ of $R$, then remaining $R$
\State Add $e$ to $U$ iff $f(U\cup\{e\})>f(U)$, and stop when $|U|=K$
\State \Return $U$
\end{algorithmic}
\end{algorithm}

When the certificate rejects, CE builds the window one message at a
time. It scans the representatives in order of singleton value and then
the remaining candidates, and it adds a message only when its marginal
value given the current set is positive. Each test is one query on a
nested set, the current window plus one candidate. On a recap menu this
marginal test becomes a rank test. On the rank-three, six-slot menu
every pair is INDEP, so the proposal contains all six recaps, whose
joint value of $3\ln2$ falls short of the singleton sum of $6\ln2$. The
audit then keeps three independent recaps and uses the freed slots for
three private facts.
\begin{theorem}[Audit on recap menus]
\label{thm:audit}
Using at most $n$ additional nested-set queries, the audit retains a
rank-$r$ basis and $K-r$ private facts on the pairwise-recap menu,
attaining $K\ln 2$.
\end{theorem}
\begin{theorem}[Disjoint mixed families]
\label{thm:mixed}
On a disjoint union of generative copy blocks, a pairwise-recap menu,
and independent facts, the copy partition followed by the audit
attains the cardinality-constrained optimum.
\end{theorem}
In the mixed family, pairwise COPY collapses duplicate blocks, the joint
test rejects rank-deficient recaps, and the audit keeps an independent
set that includes the private facts. After $n$ singleton queries and
$\binom{n}{2}$ pair queries, an accepted branch uses one joint query,
and a rejected branch adds at most $n$ nested-set queries instead of
evaluating every feasible window (\cref{tab:query-cost}). These counts
are oracle queries. They do not
imply that CE makes fewer language-model calls than every retrieval or
summary baseline, so we measure those costs separately. Full proofs are
in the supplement.

\begin{table}[t]
\captionsetup{position=bottom}
\centering
\small

\begin{tabularx}{\columnwidth}{@{}lXl@{}}
\toprule
Selector & Queries & Guarantee\\
\midrule
Surface & per-item record & $1/K$ on copy construction\\
Pairwise & singletons and pairs & $r/K$ on recap menu\\
CE & $\binom{n}{2}$ pairs, one joint, at most $n$ audit & 1 on analyzed families\\
Value-oracle greedy & conditional marginals & $1-1/e$ generally\\
\bottomrule
\end{tabularx}
\caption{Query effort and guarantees on the analyzed families. $n=|E|$.}
\label{tab:query-cost}
\vspace{-0.2cm}
\end{table}

\subsection{Selection Before Compression}
\label{sec:select-compress}

A correct window must still pass through the compressor that writes the
next context. The identity below diagnoses where any remaining loss
comes from. In language agents, the selected messages are often compressed
again to fit a word budget $B$. Let $C_B$ be any compressor that emits
at most $B$ words, and write $\tilde f(S;C_B)=\MI(Z;C_B(Y_S))$. For an
optimal window $S_\star$ and a selected window $S$, the total loss
separates exactly into selection omission and compression loss.
\begin{theorem}[Select-then-compress decomposition]
\label{thm:select-compress}
\begin{equation}
 f(S_\star)-\tilde f(S;C_B)
 =\underbrace{f(S_\star)-f(S)}_{\text{selection omission}}
 +\underbrace{f(S)-\tilde f(S;C_B)}_{\text{compression loss}}.
\end{equation}
\end{theorem}
Although the identity is elementary, its value lies in diagnosis. For a
compressor $C_B$ applied only to $Y_S$, the compression term is
nonnegative by the data-processing inequality, so no compressor can
recover the first term, which is fixed before the compressor sees the
candidates. Holding $C_B$ and $B$ fixed in a comparison isolates the
contribution of selection. For example, with $K=B=4$ one-word facts, a
window of four restatements of one bit incurs $3\ln2$ of selection
omission even under perfect compression, whereas a window of four
distinct facts lets the same compressor preserve all $4\ln2$. If the
compressor then keeps only two of these facts, the remaining $2\ln2$ is
compression loss. A large omission term calls for better selection or
the audit, and a large compression term calls for a better
summarizer.

\textbf{From Exact Queries To Prompted Judges.}
The guarantees above use exact set values. If the history already fits
the context, selection has nothing to recover. In the experiments a
prompted judge answers each pairwise or joint query by reading the
messages. Acceptance is then a stopping decision on those answers; it
matches \cref{prop:cert-sound} when the answers equal the exact set
values. If each comparison is wrong with probability at most
$\varepsilon$, the probability that CE's execution differs from its
exact-oracle execution is at most $Q\varepsilon$
(\cref{prop:judge-noise}).
\begin{proposition}[Conditional effect of query errors]
\label{prop:judge-noise}
If at most $Q$ comparisons are queried and each answer is wrong with
probability at most $\varepsilon$, CE matches its exact-oracle execution
with probability at least $1-Q\varepsilon$, without an independence
assumption.
\end{proposition}
This bound describes how such errors propagate. \Cref{sec:query-ablation}
reports the empirical judge-error screens.

\section{Experiments}
\label{sec:experiments}
\label{sec:e1}
\label{sec:fov-collision}
\label{par:interpolation}
\label{sec:xor-reject}
\label{sec:linear}
\label{sec:e6}
\label{par:e6b}
\label{par:dsga}

The experiments move from exact queries to prompted judges. Each
subsection states the claim it checks: the predicted ratios, a public
benchmark, selection versus compression, and call cost.

\textbf{Setup.}
Research question 1 (RQ1) uses exact rank oracles over the Galois field
GF(2), with no LLM in the loop, and RQ2 uses
LongMemEval-S \citep{wu2025longmemeval}. RQ3 and RQ4 use controlled
agent histories with seeded restatements, recaps, and updates, so that
the gold evidence is known. In all language studies, prompted judges
built on Qwen, MiniMax, and DeepSeek models stand in for the pairwise
and joint queries. Specifically: LongMemEval-S uses DeepSeek Flash reader
and MiniMax M2.7 judge/grader (the blind hold-out is graded by MiniMax
M2.7); RQ3/RQ4 histories use MiniMax M2.7 and Qwen 3.8 27B as actors with
the other model as judge; team handoff uses DeepSeek Flash; the
exact-oracle ablation uses no LLM. Prompts, protocols, and full intervals
are in the supplement.

\textbf{Baselines.}
We compare CE with three families of selectors. (1)~Surface selectors
include exclusive ranking, span Jaccard, span coverage, Recent-$K$,
retrieval-augmented generation (RAG) top-$K$, and maximal marginal
relevance (MMR) reranking \citep{carbonell1998mmr}. (2)~The pairwise
selector is the optimistic pairwise greedy of Downie et al.\
\citep{downie2023tac}. Full-access value-oracle greedy on $f$ requires a
marginal query per candidate at each step; we list it as a reference in
Table~2 and use query-limited pairwise greedy and the audit branch as
its counterparts. (3)~Compression policies include direct summary of the
full history, rolling and stepwise summary, and a budget-matched rolling
summary that receives about CE's call budget. An ablation further adds
query levels one at a time.

\subsection{Exact-Oracle Validation (RQ1)}
\label{sec:exact}

This subsection checks that the ratios of \cref{sec:formalization} hold
when every query is exact.

\textbf{Restated Commitments And Pairwise Recaps.}
In the copy construction, each of $K$ sources offers either a
restatement of one shared bit or a private fact. Exclusive ranking,
span Jaccard ($\tau{=}0.5$), and span coverage keep the $K$ restatements
and attain exactly $1/K$, uniform random selection does strictly better
(\cref{prop:random-copy}), and CE attains $1$. Pairwise selection fails
once recaps appear. On an XOR triple plus a private fact at $K{=}3$,
Downie optimistic pairwise greedy wastes a slot on the redundant parity
and attains $2/3$, whereas CE's joint check rejects and the audit
recovers the optimum. On the pairwise-recap menu ($r{=}3$, $K{=}6$),
Downie and surface selection fill the window with recaps and attain
$1/2$, while CE keeps a basis and attains $1$
(\cref{fig:ratio-hierarchy}).

\textbf{Scaling Check.}
To rule out an artifact of the displayed examples, we evaluated
$1{,}900$ randomized menus with exact GF(2)-rank queries, comprising
$600$ copy and $1{,}300$ recap instances with $100$ encodings per frozen
parameter cell. Across copy capacities $K\in\{2,3,4,6,8,12\}$, surface
selection retained exactly $1/K$ of the optimum, while pairwise copy
recovery and CE retained all of it. Across ranks $r=2$--$6$ and $13$
recap-menu cells up to $(r,K)=(6,63)$, surface selection and the frozen
worst-case pairwise tie order attained $r/K$, whereas CE rejected every
rank-deficient menu and its audit attained the optimum. All $7{,}600$
selector--instance outcomes matched the predicted ratios.

\textbf{Select, Then Compress.}
\label{sec:exact-stc}
On these menus with word budget $B{=}K$, direct summary retains $1/K$
on restated commitments and $1/2$ on the $r{=}3$ recap menu, while
select-then-compress retains $1$ in both cases
(\cref{thm:select-compress}).

\subsection{Public Benchmark: LongMemEval-S (RQ2)}
\label{sec:longmemeval-containment}
This subsection checks whether a prompted-judge version of CE helps a
reader on a public long-memory benchmark, beyond retrieval alone.
LongMemEval-S embeds curated questions in long, simulated, and
human-edited dialogues \citep{wu2025longmemeval}. From its 500
questions, we evaluate a $200$-item subset and a
disjoint, blind-graded hold-out ($n{=}150$). Both arms use the
same reader and an $80$-word output cap. The direct-summary baseline
compresses the full history, whereas CE retrieves at most $30$ sessions,
selects up to $K{=}8$ of them, and applies the same summary step. For
each item we record whether the gold evidence survives and whether the
reader answers correctly.

\begin{table}[t]
\captionsetup{position=bottom}
\centering
\small

\setlength{\tabcolsep}{3pt}
\begin{tabularx}{\columnwidth}{@{}Xccc@{}}
\toprule
Protocol & Accuracy & Evidence kept & $n$\\
\midrule
200-item subset & 0.705 / \textbf{0.840} & 0.415 / \textbf{0.560} & 200\\
Blind hold-out & 0.673 / \textbf{0.753} & 0.360 / \textbf{0.460} & 150\\
\bottomrule
\end{tabularx}
\caption{LongMemEval-S with a shared 80-word output cap. Each cell
reports full-history direct summary / retrieve--select--summarize (CE),
and higher is better.}
\label{tab:longmemeval-main}
\end{table}

\begin{table*}[t]
\centering
\small
\caption{Exact retention under fixed budgets. Left: extractive
containment on forced-gap packs at $B=80$. Right: exact key-state score
on ledger, schedule, and plain-revision packs, averaged over
$B\in\{20,40,60\}$, where the query-agnostic arm packs messages
chronologically. CE retains every target in both settings, while other
selectors succeed only on complementary subsets.}
\label{tab:exact-retention}
\begin{minipage}[t]{0.48\textwidth}
\centering
\textbf{Forced-gap packs ($B=80$)}\\[2pt]
\begin{tabular}{@{}lccc@{}}
\toprule
Selector & High interf. & Revision & Multi-hop\\
\midrule
Surface & 0 & 0.083 & 0\\
Recent-$K$ & 0 & 1 & 0.133\\
RAG-top-$K$ & 1 & 0 & 1\\
CE & \textbf{1} & \textbf{1} & \textbf{1}\\
\bottomrule
\end{tabular}
\end{minipage}\hfill
\begin{minipage}[t]{0.48\textwidth}
\centering
\textbf{Exact key-state packs (mean)}\\[2pt]
\begin{tabular}{@{}lccc@{}}
\toprule
Selector & Ledger & Schedule & Plain revision\\
\midrule
Query-agnostic & 0 & 0 & 0\\
Recent-$K$ & 0.367 & 0.708 & 0.667\\
RAG-top-$K$ & 1 & 1 & 0\\
CE & \textbf{1} & \textbf{1} & \textbf{1}\\
\bottomrule
\end{tabular}
\end{minipage}
\end{table*}

CE improves both outcomes on both sets (\cref{tab:longmemeval-main}).
On the $200$-item subset, accuracy rises from $0.705$ to $0.840$
(exact McNemar $p=1.98\times10^{-4}$) and gold-evidence retention from
$0.415$ to $0.560$ (gap $+0.145$, paired 95\% confidence interval (CI)
$[0.090,0.205]$). On the
hold-out, whose grader never sees arm identity, accuracy rises from
$0.673$ to $0.753$ (gap $+0.080$, paired 95\% CI $[0.009,0.152]$,
$p=0.043$) and retention from $0.360$ to $0.460$ (gap $+0.100$, CI
$[0.048,0.153]$). The two outcomes need not move together, because
retention measures what selection preserves, whereas accuracy
also depends on whether the reader uses it. The joint check accepted,
and the audit was therefore skipped, on $109$ of the $200$
items ($54.5\%$). These gains come at a cost, since the run ledgers
record about $50$ application programming interface (API) requests per
paired item once both arms, judge
calls, retries, and grading are counted.

Because the CE arm also retrieves, we ran a retrieval-only control on
the same $200$ items with the same reader, recall pool, and summary
step but without pairwise or joint queries. Summarizing all $30$
retrieved sessions reaches an accuracy of $0.760$, and summarizing the
$K{=}8$ sessions most similar to the question reaches $0.775$, both
below CE's $0.840$ (exact McNemar $p=0.017$ and $p=0.041$, with a
paired 95\% CI of $[0.010,0.125]$ for the second gap). Retrieval
explains part of the gain over full-history compression, and relational
selection adds a further $0.065$ under the same eight-session budget. CE also keeps more evidence than the top-8
control ($0.560$ against $0.515$), although this difference is not
significant ($p=0.15$). On the blind hold-out, scored by its own
grader, the two controls reach $0.673$ and $0.713$ against CE's
$0.753$. CE beats the $30$-session summary ($p=0.029$), but the
eight-session gap shrinks to $+0.040$ ($12$ against $6$, $p=0.24$) and
containment is tied ($0.460$ against $0.467$). Pooling the two sets, the accuracy
advantage over the eight-session summary is $+0.054$ ($36$ against
$17$, $p=0.013$, 95\% CI $[0.014,0.094]$).

A rolling summary does not close this gap under the same cap. Folding
the $30$ retrieved sessions one at a time into an $80$-word summary
answers $84$ questions ($0.420$) and retains evidence on $74$ ($0.370$).
CE wins $90$ of $96$ discordant items in accuracy
($p=2.5\times10^{-20}$) and $49$ of $60$ in retention
($p=7.6\times10^{-7}$), within every question type. Rewriting after
every session erodes early facts, so this fold falls below direct
summary. Rewriting once every five sessions, six updates, reaches
$0.655$ ($131/200$) with retention $0.410$, close to direct summary
($-0.050$, $p=0.26$). CE still leads that fold by $0.185$ in accuracy
($54$ against $17$, $p=1.3\times10^{-5}$, 95\% CI $[0.105,0.265]$) and
by $0.150$ in retention ($p=2.8\times10^{-6}$). When the inputs are
unmatched the comparison can reverse. On an earlier $n{=}120$ slice a
rolling summary reaches $0.725$ against $0.592$ for CE (Holm-adjusted
$p{=}0.013$), because CE passes up to eight raw sessions while rolling
passes a short summary. Under a shared cap, CE beats full-history
compression on both sets, the eight-session retrieval summary on the
$200$-item and pooled sets, and both rolling folds. The hold-out
eight-session gap is smaller ($+0.040$, $p=0.24$). The retrieval
controls above hold retrieval fixed, and the exact-oracle ablation below
varies query levels.

\subsection{Selection Versus Compression Under A Shared Budget (RQ3)}
\label{sec:llm-summary}
\label{sec:controllable-main}

This subsection separates the two loss terms of
\cref{thm:select-compress}. The benchmark evidence can be scored only by
string containment, so it mixes them. The tasks here hold the reader and the
final word budget fixed, vary only selection, and score evidence
exactly, so differences between arms come from the selection step. A query-agnostic
arm compresses or packs the full candidate pack, while CE first selects
and then compresses or packs the selected messages under the same
budget.

\textbf{Exact Retention.}
\label{sec:forced-gap-exact}
With extractive containment and no LLM grader, CE retains every target
in all three forced-gap settings, while surface selection retains at
most $0.083$ (\cref{tab:exact-retention}, left). Recent-$K$ succeeds
only on revisions, and RAG-top-$K$ only on interference and multi-hop
packs. On exact key-state packs, chronological packing retains none of
the current gold, while CE retains all of it at every
$B\in\{20,40,60\}$ (\cref{tab:exact-retention}, right). Each baseline
covers a complementary subset of settings, and CE covers all of them.

\textbf{Budget And Replication.}
\label{sec:allergy-curve}
\label{sec:deepseek-replication}
Exact retention shows what selection can preserve. On the harder Qwen
protocol both arms share the reader and the word budget, and the score
is answer containment with no judge in the chain. CE's allergy gain
shrinks from $1.00$ at $B{=}8$ to $0.38$ at $B{=}30$; the ledger gain
stays at $1.00$ and the same-entity gain at $0.59$ ($n{=}32$ per cell).
A tight budget makes a query-agnostic summary more likely to drop a
slot-critical fact that selection keeps
(\cref{thm:select-compress}). A matched DeepSeek Flash replication
($n{=}32$ per cell) gives gains of $+0.59$, $+0.56$, and $+1.00$ for
same-entity, allergy, and ledger at $B{=}20$, and each paired interval
excludes zero.

\textbf{Relations In Agent-Written Histories.}
Recaps also appear when agents are not asked to repeat prior
requirements. Across nine 24-turn transcripts per model, pairwise
consistency checks were about one in ten agent sentences, and $69$ of
$92$ later checks for MiniMax and $33$ of $56$ for Qwen related two or
three requirements. The other model judged $89\%$ and $70\%$ of those
check--input pairs INDEP.

\textbf{Team Handoffs.}
\label{sec:team-handoff}
The same hierarchy is tested on a multi-writer history. In $30$ seeded
logs a planner, a specialist, a worker, an auditor, and a tool write
$12$ messages, and the next coordinator keeps $K{=}4$
(supplement). The window must hold two numbers that
four later confirmations name without stating. Recency and lexical
selection keep both in $0/30$ logs. Under the prompted judge, Downie
pairwise and CE both keep both in $30/30$: the judge already ranks the
gold messages above those confirmations, so CE's four joint queries
only confirm that window. Under exact goal labels the window counts
are $0$, $0$, $3$, $30$, and $30$ for recency, lexical, Downie,
selective CE ($M{=}0.25$), and CE. Flat singleton scores cannot rank
the two facts above a confirmation that names both.

\subsection{Long-Horizon Cost And Ablation (RQ4)}
\label{sec:retention-brief}

This subsection asks whether CE's retention comes from extra calls or
from the certificate, and whether each query level is needed. Earlier
studies select a window once. Here the agent reselects it every turn
as requirements arrive, and each reselection costs calls. The task is a
scripted $30$-turn dialogue with six standing requirements.
Requirements $A$--$D$ arrive at the
start and $E$--$F$ at turn $12$. Each later turn adds a restatement or
a pairwise recap with probability $\rho/2$ each, and tool noise
otherwise. Every policy sees the same seeded transcript. We compare
$30$ paired trajectories per actor at $K{=}6$ and $\rho{=}0.5$, scoring
overall recall and post-update (late) recall.

\begin{table}[t]
\captionsetup{position=bottom}
\centering
\setlength{\tabcolsep}{3.5pt}
\begin{tabular}{@{}l lccc@{}}
\toprule
Policy & Actor & Recall & Late recall & Calls/turn\\
\midrule
\textbf{CE} & MiniMax & \textbf{$0.980$} & \textbf{$0.967$} & $6.89$\\
Rolling summary & MiniMax & $0.947$ & $0.919$ & $2.04$\\
\midrule
\textbf{CE} & Qwen & \textbf{$0.984$} & \textbf{$0.974$} & $6.53$\\
Rolling summary & Qwen & $0.669$ & $0.596$ & $1.96$\\
Stepwise summary & Qwen & $0.913$ & $0.907$ & $2.08$\\
Downie pairwise~\citep{downie2023tac} & Qwen & $0.677$ & $0.551$ & $5.73$\\
MMR reranking~\citep{carbonell1998mmr} & Qwen & $0.457$ & $0.327$ & $1.02$\\
\bottomrule
\end{tabular}
\caption{Long-horizon retention on scripted 30-turn dialogues at
$K{=}6$, $\rho{=}0.5$ ($n{=}30$ trajectories per actor). Higher recall
is better. Calls include actor and selector.}
\label{tab:retention-main}
\end{table}

\begin{figure}[t]
\centering
\includegraphics[width=0.85\columnwidth]{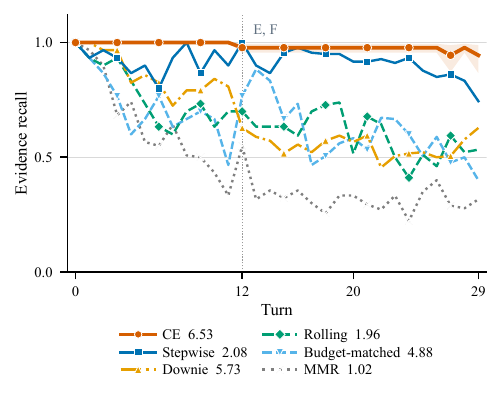}
\caption{Evidence recall across the 30 turns of the Qwen task in
\cref{tab:retention-main} ($K{=}6$, $\rho{=}0.5$, $n{=}30$).
The vertical mark is the turn when requirements $E$ and $F$ arrive.
The legend gives LLM calls per turn, and the band on CE is its
turn-wise bootstrap interval.
Budget-matched is a rolling summary given about CE's call budget,
and its curve stays with the cheaper summaries.}
\Description{Line chart of evidence recall over 30 turns for six Qwen policies. A pale band shows CE's turn-wise bootstrap interval. CE stays above 0.94 at 6.53 calls per turn. Stepwise summary ends at 0.74 with 2.08 calls. After requirements E and F arrive at turn 12, Downie pairwise, rolling summary, the budget-matched rolling summary, and MMR end at 0.63, 0.53, 0.40, and 0.32, with 5.73, 1.96, 4.88, and 1.02 calls per turn.}
\label{fig:cost-retention}
\end{figure}

\textbf{Does CE Retain More, And At What Cost?}
CE has the highest recall and late recall for both actors
(\cref{tab:retention-main}), and all paired gaps to CE are
Holm-significant. The price is paid in calls, since CE uses
$6.5$--$6.9$ LLM calls per turn, about three times as many as rolling or
stepwise summary. Extra calls alone do not buy CE's retention, however
(\cref{fig:cost-retention}). Rolling summary given a near-matched budget
of $4.88$ calls per turn retains $0.656$ on Qwen, and Downie pairwise
retains $0.677$ at $5.73$ calls because pair values cannot expose
jointly redundant recaps (\cref{thm:linear-downie}). Summaries remain
competitive for the stronger actor. On MiniMax, rolling summary comes
within $0.033$ of CE at about one third of its calls, and its
budget-matched variant comes within $0.035$.

\textbf{Is Every Query Level Needed?}
\label{sec:query-ablation}
With exact oracles on the scripted task ($K{=}8$, $\rho{=}0.5$,
$n{=}30$), each level adds retention. Containment rises from $0.761$
with surface selection to $0.833$ with pairwise checks, and the audit
recovers full containment (\cref{tab:query-ablation}). Pair checks
remove restatements; the audit removes the recap redundancy that pairs
cannot see. Across $355$ pair labels from $26$ copy, recap, and XOR
instances, kind agreement with the exact oracle was $0.952$ for MiniMax
and $0.994$ for Qwen, and both judges chose the oracle branch on all
$26$ instances (Wilson lower bound $0.871$). On $30$ parity-cycle
contexts, MiniMax returned $0/30$ false certificates and Qwen $14/30$.
A separate two-judge screen of $60$ false-certificate cases recorded
$10/60$ false acceptances; counted separately, MiniMax accepted $12/60$
and Qwen $30/60$, and the screen accepted $53/60$ additive controls.
The LongMemEval and retention gains remain outcomes under the stated
protocols.

\begin{table}[t]
\captionsetup{position=bottom}
\centering
\small

\begin{tabular}{@{}lcccc@{}}
\toprule
Arm & Cont. & Ret. & Pairs & Audit \\
\midrule
Surface & $0.761$ & $0.940$ & $0$ & $0$ \\
+ Pairwise & $0.833$ & $0.957$ & $69.9$ & $0$ \\
+ Audit & $\mathbf{1.000}$ & $\mathbf{1.000}$ & $69.9$ & $0.733$ \\
\bottomrule
\end{tabular}
\caption{Exact-oracle ablation on the scripted retention task
($K{=}8$, $\rho{=}0.5$, $n{=}30$). Cont.\ is the share of evaluations
whose window holds every current requirement, Ret.\ the mean share of
current requirements retained, Pairs the mean number of pair checks per
evaluation, and Audit the share of evaluations that enter the audit.}
\label{tab:query-ablation}
\vspace{-0.3cm}
\end{table}

\FloatBarrier
\section{Conclusion}
\label{sec:conclusion}

Certified Escalation decides when existing checks suffice to commit a
context window and when one joint query should trigger an audit. Under
exact set-value queries, a valid COPY/INDEP partition plus an accepted
joint check certifies an optimal window for any normalized monotone
submodular objective; the audit recovers an optimum on the analyzed recap
menus and disjoint copy-plus-recap families. With prompted judges, the
same check gives a practical stopping test; on the pilot instances both
judges chose the oracle branch on all $26$ instances (Wilson lower bound
$0.871$), and CE improves accuracy and retention on LongMemEval-S and
scripted retention tasks.

\bibliographystyle{ACM-Reference-Format}
\bibliography{references}

\clearpage
\appendix

\section{Restated results and full proofs}
\label{sec:appendix-proofs}

This appendix follows the order of the main paper. The present
section gives the full proofs. Theorem numbers match the main text.
Theorem~1 is the surface lower bound, Theorem~2 the pairwise lower
bound, Theorem~3 copy recovery, Theorems~4 and~5 the audit guarantees
on recap families and on their disjoint union with copy blocks, and
Theorem~6 the select-then-compress identity. Corollary~1, stated only
here, names the surface rules that meet the bound of Theorem~1. The
proof of Theorem~2 also contains the proof of the randomized pairwise
bound, and a separate subsection proves certificate soundness and the
judge-noise bound. The random-selection proposition is proved in the
main text and is not repeated. The identity-or-miss result and the
submodularity fact at the end of this section are supporting material.

The remaining sections support the experiments. \Cref{sec:app-e1}
shows a budget scan on an exact-oracle environment, and
\cref{sec:app-repro} lists the priors, channels, and seeds of every
exact-oracle run. \Cref{sec:app-llm} covers the experiments with
language-model agents, including the judge validation, the exact menu
tables, the retention task, the LongMemEval-S controls, the team
handoff logs, query costs, and the prompts. \Cref{sec:app-omit}
records an exploratory analysis of revisions and the follow-up
check that followed it.

\subsection{Proof Of Theorem~1}

\begin{theorem}[No constant-factor surface coordinator]
For every surface coordinator $\Pi$ and every integer $K\ge 2$
there is a discrete instance, with surface record $\mathcal D$, such that
\begin{equation}
    \frac{f\bigl(\Pi(\mathcal D,K)\bigr)}{f(S_{\mathrm{opt}})}
    \;\le\;
    \frac1K,
\end{equation}
where $S_{\mathrm{opt}}\in\mathcal{F}$ maximizes $f$. Discrete greedy of
$f$ attains $S_{\mathrm{opt}}$ on this instance.
\end{theorem}

Let $K\ge 2$. The ground set contains two named items $h_i$ and $r_i$
for each $i\in\{0,\ldots,K-1\}$,
\begin{equation}
    E=\set{h_i,r_i:i=0,\ldots,K-1},
\end{equation}
and $\mathcal{F}=\set{S\subseteq E:|S|\le K}$. Assign pairwise disjoint
topic spans $F_{h_i}=\set{(i,c):0\le c<8}$ and
$F_{r_i}=\set{(1000+i,0)}$. Every pairwise span Jaccard among distinct
items is then $0$. Any further per-item descriptor (an embedding of
the item's text, say) is likewise assigned now, before the kernels are
chosen; the argument below uses only that $\mathcal D$ is fixed first. This
fixes the surface record $\mathcal D$, and every pairwise function of it,
independently of the observation kernels.

A noiseless item of a fair bit has singleton mutual information
$\ln 2$. Every kernel assignment in which each item is such a read
therefore induces the same singleton scores $s_e=\ln 2$ and the same
record $\mathcal D$. A surface coordinator $\Pi$ returns
$S=\Pi(\mathcal D,K)\in\mathcal{F}$ before the kernels are distinguished.

If $S=\varnothing$, set every item to observe a distinct fair bit.
Then $f(S)=0$ and $f(S_{\mathrm{opt}})=K\ln 2$, so the ratio is $0$.

If $S\neq\varnothing$, couple every $e\in S$ to one shared fair bit $W$,
and let every unused item observe a distinct private fair bit, all
independent of $W$ and of each other. Conditional independence holds.
Then $f(S)=\ln 2$. At least $K$ items lie outside $S$, each a private
bit, so selecting $K$ of them is feasible in $\mathcal{F}$ and yields
$f=K\ln 2$. Discrete greedy attains this value: the first pick may be
any item ($s_e=\ln 2$); after an item of $W$
is committed, remaining items of $W$ have $\Delta\mathrm{IG}=0$, so
later picks are private bits, and after $K$ picks
$f=K\ln 2$. Hence $f(S_{\mathrm{opt}})=K\ln 2$ and the ratio is
$1/K$.

The same record $\mathcal D$ is compatible with the kernels in which every
item observes a distinct bit. On that twin instance the set $S$ can
be optimal. No function of $\mathcal D$ alone can be near-optimal on both
kernels. $\blacksquare$

\subsection{Proof Of Corollary~1}

\begin{corollary}[Named members of the class]
\label{cor:class-members}
Exclusive-name ranking of singleton $\MI$, span-Jaccard filtering at any
fixed $\tau\in(0,1]$, and greedy span coverage each have ratio
$\le 1/K$ on some discrete instance. On the instance below the ratio
is exactly $1/K$ for all three.
\end{corollary}

Reuse the ground set and disjoint spans of the theorem, and fix kernels:
restatement $h_i$ observes bit $0$ noiselessly; fact $r_i$ observes bit $i$
noiselessly; $Z=(\Theta_0,\ldots,\Theta_{K-1})$ independent fair bits
($X$ dummy). Every singleton equals $\ln 2$. Exclusive ranking by
decreasing $\MI$, then name string, selects all restatements because each
\texttt{hall} name precedes each \texttt{room} name. Pairwise
restatement Jaccard is $0$, so for every $\tau\in(0,1]$ the Jaccard
filter never skips a restatement and returns the same set. Coverage
maximizes newly covered cells: each restatement span has eight cells,
each fact span one, all disjoint, so coverage takes the $K$
restatements.
In all three cases $f=\ln 2$. Discrete greedy commits one restatement
and then $K-1$ facts, so $f=K\ln 2$. The ratio is $1/K$.
$\blacksquare$

\subsection{Proof Of Theorem~2}

\setcounter{theorem}{1}
\begin{theorem}[Pairwise values cannot certify higher-order rank]
For every deterministic pairwise-value coordinator $\Pi$ and integers
$2\le r<K\le2^r-1$, there are two mutual-information instances under
conditional independence, with the same singleton and pair-value table,
on one of which $\Pi$ has ratio at most $r/K$.
\end{theorem}

Let $E$ contain $N=2K-r$ labels. A pairwise-value coordinator receives
only the singleton values and the pair values. Let $T^\star$ be the
table in which every singleton equals $\ln 2$ and every distinct pair
equals $2\ln 2$, and let $S=\Pi(T^\star)\in\mathcal{F}$.

\emph{World $\omega_1$.} Let $W_1,\ldots,W_r$ and $C_1,\ldots,C_{K-r}$ be
independent fair bits, and set $Z=(W,C)$. Because $|E\setminus S|\ge K-r$,
choose $P\subset E\setminus S$ with $|P|=K-r$ and write $M=E\setminus P$,
so $|M|=K\le 2^r-1$. Inject $M$ into the nonzero vectors of
$\mathrm{GF}(2)^r$ so that the image of $M$ has rank $r$; if $|S|\ge r$,
put a basis inside $S$. Observation $Y_e$ is the corresponding parity of
$W$ when $e\in M$, and a distinct bit $C_j$ when $e\in P$. Each $Y_e$ is
a function of $Z$, so
$p(y_A\mid Z,A)=\prod_{e\in A}p(y_e\mid Z,e)$, which is conditional
independence.
Since $H(Y_A\mid Z)=0$, the objective is the mutual information
$f_1(A)=\MI(Z;Y_A)=H(Y_A)$. A nonzero parity and a private bit each have
entropy $\ln 2$. Any two distinct nonzero masks are linearly independent
over $\mathrm{GF}(2)$, so they contribute entropy $2\ln 2$; two private
bits are independent; and a private bit is independent of every parity.
Thus every singleton equals $\ln 2$ and every distinct pair equals
$2\ln 2$. The table is $T^\star$, so $\Pi$ returns $S$. The items of $S$
lie in $M$, hence $f_1(S)=\mathrm{rank}(S)\ln 2$. This rank equals $r$
when $|S|\ge r$, and is at most $|S|$ otherwise, so
$f_1(S)\le r\ln 2$. A basis of $r$ masks from $M$ together with $P$ is a
feasible window of value $K\ln 2$, and no feasible window can exceed
$K\ln 2$ because $H(Z)=K\ln 2$. The ratio is therefore at most $r/K$,
and equals $r/K$ whenever $|S|\ge r$.

\emph{World $\omega_2$.} Let $Z'=(B_e)_{e\in E}$ be independent fair bits
and set $Y_e=B_e$. Each observation is a function of $Z'$, so conditional
independence holds and $f_2(A)=\MI(Z';Y_A)=|A|\ln 2$. The table is again
$T^\star$, $\Pi$ returns the same set $S$, and every cardinality-$K$
window has value $K\ln 2$.

The two worlds therefore satisfy conditional independence, realize
mutual information, agree on every singleton and every pair, and induce
the same coordinator output, while $\omega_1$ gives the ratio above.
$\blacksquare$

For the transcript-realistic pairwise-recap menu, take the selected
items to be the recaps. Downie optimistic pairwise greedy has residual
$\ln2$ for every unused recap; with recap-before-fact ties it returns
the full menu. Exclusive ranking, fixed-threshold Jaccard, and coverage
make the same choice under the spans specified in the main-text
definition of the pairwise-recap menu. The pairwise-recap menu has
$K=r(r+1)/2$ and ratio $2/(r+1)$; the complete nonempty menu has
$K=2^r-1$ and ratio $r/(2^r-1)\to0$.

\textbf{Proof Of The Randomized Pairwise Lower Bound.}
Fix any randomized pairwise-value coordinator $A$ and take $K$
sufficiently large. The deterministic argument places every private bit
outside one returned window. Since $A$ returns a distribution, that
placement has no single target. Let $r=\lceil 2\log_2 K\rceil$,
$m=K-r$, and $n=2^r-1+m$, for $K$ large enough that $r<K$. Let $\omega$
range uniformly over assignments of $m$ labels to independent private
bits and of the other $2^r-1$ labels to the distinct nonzero parities of
$r$ fair bits. As in $\omega_1$ above, every assignment satisfies
conditional independence, the objective is mutual information, every
singleton equals $\ln 2$, and every distinct pair equals $2\ln 2$. The
table is therefore the same for every $\omega$, and the conditional law
of the output $S$ given $\omega$ does not depend on $\omega$. There are
only $r+m=K$ independent bits in total, so $f_\omega(S_\star)=K\ln 2$
for every assignment. For a fixed window of size at most $K$, the
selected parities contribute at most $r\ln 2$ and the expected number
of captured private bits is at most $Km/n$. Averaging that bound over
the $\omega$-independent output law gives
\begin{equation}
  \mathbb{E}_{\omega}\,\mathbb{E}_{A}[f_\omega(S)]
  \le (r+Km/n)\ln 2 = O(\log K).
\end{equation}
Because $f_\omega(S_\star)$ does not depend on $\omega$ or on $S$,
\begin{equation}
  \mathbb{E}_{\omega}\,\mathbb{E}_{A}
  \Bigl[\frac{f_\omega(S)}{f_\omega(S_\star)}\Bigr]
  \le \frac{r}{K}+\frac{m}{n}.
\end{equation}
Averaging over $\omega$ yields one assignment such that
\begin{equation}
  \mathbb{E}_{A}
  \Bigl[\frac{f_\omega(S)}{f_\omega(S_\star)}\Bigr]
  \le \frac{r}{K}+\frac{m}{n}.
\end{equation}
The choice $r=\lceil 2\log_2 K\rceil$ gives $2^r\ge K^2$, so
$n\ge K^2-1$ and $m/n=O(1/K)$. Together with $r/K=O(\log K/K)$, the
expected ratio on that assignment is $O(\log K/K)$.

\subsection{Proof Of Theorem~3}

\setcounter{theorem}{2}
\begin{theorem}[Copy recovery]
On a generative redundant-copy model, the pairwise copy test returns
the blocks $c^{-1}(j)$. Cluster assignment maximises $f$ on
$\mathcal{F}$ and matches discrete greedy of $f$. The instance of
Theorem~1 is such a model, with ratio $1$ for the copy branch on that
family and $1/K$ for every surface coordinator.
\end{theorem}

Write $Z=(W_1,\ldots,W_m)$ independent and $Y_e$ a noiseless sufficient
statistic of $W_{c(e)}$, so $\MI(W_{c(e)};Y_e)=H(W_{c(e)})$. Conditional
independence of distinct $e,e'$ given $Z$ and independence of the
$W_j$ give, for $c(e)=c(e')=j$,
\[
\MI(Z;Y_e,Y_{e'})
\;=\;
H(W_j)
\;=\;
\max\bigl(\MI(Z;Y_e),\MI(Z;Y_{e'})\bigr),
\]
hence COPY. For $c(e)\neq c(e')$,
\[
\MI(Z;Y_e,Y_{e'})
\;=\;
H(W_{c(e)})+H(W_{c(e')})
\;=\;
f(\{e\})+f(\{e'\}),
\]
hence INDEP. No pair is PARTIAL. Union-find on COPY therefore
recovers the nonempty fibres of $c$. Within a fibre every pair is
COPY; across fibres every pair is INDEP. One representative per
fibre has $f(R)=\sum_j H(W_j)=\sum_{e\in R}f(\{e\})$, so the test
accepts.

On this $f$, the conditional gain of $e$ given $S$ is $H(W_{c(e)})$ if
no item of $c(e)$ is in $S$ and $0$ otherwise. Cluster assignment
uses the same scores, hence matches discrete greedy. Both hit
$\min\bigl(K,m\bigr)$ highest-entropy coordinates subject to
$|S|\le K$, which maximises $f(S)=\sum_j H(W_j)\,
\mathbf{1}[S\text{ hits }c^{-1}(j)]$ on
$\mathcal{F}$.

For Theorem~1, set $W_0$ to the shared restatement bit and $W_i$ to
fact $i$'s bit. Then $c(h_i)=0$ for every restatement, $c(r_0)=0$, and
$c(r_i)=i$ for $i\ge 1$. Pairwise $f(\{h_i,h_{i'}\})=\ln 2$ while
every restatement--restatement span Jaccard is $0$. The copy branch
therefore returns ratio $1$ on the same kernels that force every
surface coordinator to $1/K$. $\blacksquare$

An XOR triple $Y_1=A$, $Y_2=B$, $Y_3=A\oplus B$ on uniform independent
bits $A,B$ has every pair INDEP and $f(\{1,2,3\})=2\ln 2<3\ln 2$, so
the representative-sum check rejects. Complementary identity-or-miss
mentions of a common entity $X$ are PARTIAL (the union still reduces $H(X)$),
so they are not merged into a copy block.

\begin{lemma}[COPY dominance]
\label{lem:copy-dominance}
Let $f$ be monotone and submodular. If $f(\{e,r\})=f(\{r\})$, then
$f(\{r\})\ge f(\{e\})$, and for every set $A$,
$f(A\cup\{r\})\ge f(A\cup\{e\})$. In particular, if $r\in A$ then
$f(A\cup\{e\})=f(A)$. Replacing $e$ by $r$ in any set therefore does not
decrease $f$.
\end{lemma}

Monotonicity gives $f(\{e,r\})\ge f(\{e\})$. With
$f(\{e,r\})=f(\{r\})$ this yields $f(\{r\})\ge f(\{e\})$, and the marginal
$\Delta(e\mid\{r\})=f(\{e,r\})-f(\{r\})$ is $0$. Let $B$ contain $r$ but
not $e$. Submodularity yields $\Delta(e\mid B)\le\Delta(e\mid\{r\})=0$,
while monotonicity yields $\Delta(e\mid B)\ge 0$, hence
$f(B\cup\{e\})=f(B)$. Taking $B=A\cup\{r\}$ gives
$f(A\cup\{e,r\})=f(A\cup\{r\})$, and monotonicity then gives
$f(A\cup\{r\})\ge f(A\cup\{e\})$. If $r\in A$, the same marginal
argument gives $f(A\cup\{e\})=f(A)$. Finally, if $e$ belongs to a set
$T$ and $T'=(T\setminus\{e\})\cup\{r\}$, the two claims give
$f(T')\ge f(T)$. $\blacksquare$

\subsection{Proof Of Certificate Soundness}

Let the consistent COPY blocks be $B_1,\ldots,B_m$, and let $r_i$ be
the maximum-singleton representative of block $B_i$. Within a block
every pair is COPY, so $f(\{e,r_i\})=f(\{r_i\})$ whenever
$f(\{r_i\})\ge f(\{e\})$. Consider any feasible window $T$. While $T$
contains two items from one block, replace the one with smaller
singleton value by the block representative, or delete it if the
representative is already present. \Cref{lem:copy-dominance} says that
$f$ does not decrease, and the new window is no larger. The resulting
$T'$ satisfies $f(T')\ge f(T)$ and contains at most one item from each
block. Because $f$ is normalized and submodular, the successive
marginals of $T'$ are at most the corresponding singleton values, so
$f(T')\le\sum_{e\in T'}f(\{e\})$. Each such singleton is at most the
singleton of its block representative, hence $f(T')$ is at most the sum
of the largest $K$ values among $r_1,\ldots,r_m$.

On acceptance, $f(R)=\sum_{r\in R}f(\{r\})$. Every subset $R_0\subseteq R$
is additive as well: otherwise
$f(R)\le f(R_0)+\sum_{r\in R\setminus R_0}f(\{r\})
<\sum_{r\in R}f(\{r\})$,
using that each marginal is at most the corresponding singleton.
The top-$K$ representatives therefore attain the upper bound on every
feasible $T$, which proves \cref{prop:cert-sound}. $\blacksquare$

\textbf{Proof Of The Judge-Noise Bound.}
Couple the judged run with the exact-oracle run on the same input.
The two runs issue the same queries as long as every answer agrees, so
they can first differ only at a comparison of the exact-oracle run
whose judged answer is wrong. That run issues at most $Q$ comparisons,
and each is answered wrongly with probability at most $\varepsilon$.
The union bound gives a failure probability of at most $Q\varepsilon$,
whatever the dependence between errors, which proves
\cref{prop:judge-noise}. $\blacksquare$

\subsection{Proof Of Theorem~4}

\setcounter{theorem}{3}
\begin{theorem}[Audit on recap menus]
Using at most $n=|E|$ additional nested-set queries, the audit retains a
rank-$r$ basis and $K-r$ private facts on the pairwise-recap menu,
attaining $K\ln 2$.
\end{theorem}

On a pairwise-recap menu every pair is INDEP, so every item is its own
block and representative, and each has singleton $\ln 2$. Scanning
true $f$ over the proposal adds an item if and only if it increases
the rank of the committed forms, hence keeps an independent subset.
The refill then scans the remaining representatives and adds exactly
those independent of the current basis; since the menu contains $r$
independent atoms and at least $K-r$ unused facts, it stops at $K$
independent items, of value $K\ln 2$. Each candidate is tested at most
once, so the audit uses at most $|E|$ nested-set queries, each of size
at most $K$. $\blacksquare$

\subsection{Proof Of Theorem~5 (Mixed Instances)}

\setcounter{theorem}{4}
\begin{theorem}[Mixed instances: disjoint copy and recap structure]
With $Z=(W_1,\ldots,W_m,A_1,\ldots,A_r,C_1,\ldots,C_s)$ independent
and $E=E_{\mathrm{copy}}\uplus E_{\mathrm{recap}}\uplus
E_{\mathrm{fact}}$ as in the main text, the copy test recovers the
copy blocks and rejects at the representative joint whenever
$|E_{\mathrm{recap}}|>r$, and the audit branch of Algorithm~1 attains the optimum of $f$
on $\mathcal{F}$.
\end{theorem}

\emph{Pair kinds.} Write each item as a noiseless read of a
$\mathrm{GF}(2)$ linear form over the independent fair coordinates
$(W,A,C)$ (a copy item is the unit form of its $W_{c(e)}$; a recap is
a nonzero form over the $A$-block; a fact is the unit form of its
$C_j$). For two items with forms $u\neq 0$, $v\neq 0$:
$f(\{e,e'\})=\mathrm{rank}\{u,v\}\cdot\ln 2$. If $u=v$ (same copy
block) the rank is $1=\max$, hence COPY. If $u\neq v$ the only scalar
in $\mathrm{GF}(2)$ is $1$, so $u,v$ are linearly independent, the
rank is $2=1+1$, hence INDEP. No pair is PARTIAL because every
pairwise rank is $1$ or $2$ with equality to $\max$ or to the sum. In
particular a recap and a restatement of one of its atoms are INDEP
(their forms differ), and two recaps are INDEP. Union-find on COPY
therefore merges exactly the fibres $c^{-1}(j)$ and nothing else;
blocks are COPY cliques and cross-block pairs are INDEP, so the
consistency checks pass. This proves (i).

\emph{Representative joint.} The representative set $R$ holds one item
per copy block, every recap, and every fact. $f(R)=\mathrm{rank}\cdot
\ln 2$ where the rank is $m'+\rho+s'$ with $m'\le m$ hit copy
coordinates, $s'\le s$ facts, and $\rho=\mathrm{rank}$ of the recap
forms, $\rho\le r$. The singleton sum is $(m'+|E_{\mathrm{recap}}|+s')
\ln 2$. Equality holds iff $|E_{\mathrm{recap}}|=\rho\le r$. So the
test accepts iff the recaps are jointly full rank, and rejects
whenever $|E_{\mathrm{recap}}|>r$; Algorithm~1 then invokes its
audit branch. This proves (ii).

\emph{Audit branch of Algorithm~1.} The proposal is $K$ representatives (one per
block), so it is a transversal of copy blocks, recaps, and facts of
size $K$ (ties as stated in the main text). The basis scan evaluates
true $f$ on nested subsets: adding an item raises $f$ by $\ln 2$ iff
its form is linearly independent of the committed forms, which holds
always for unhit copy and fact items and exactly $\rho\le r$ times
among recaps. The scan therefore keeps an independent subset. The
refill adds a remaining representative iff its gain
$\MI(Z;Y_e\mid Y_B)\in\{0,\ln 2\}$ is $\ln 2$, i.e.\ iff its form is
independent of $B$. Since every
coordinate has entropy $\ln 2$, any $B$ of size $K$ whose forms have
rank $K$ is optimal, and the scan-plus-refill returns such a set as
long as the ground set contains $K$ independent forms, which the
disjoint union guarantees when $|E_{\mathrm{fact}}|+m+r\ge K$ (the
feasibility condition of the main-text recap-menu definition extended by the
copy and fact parts). This proves (iii). $\blacksquare$

\subsection{Proof Of Theorem~6 (Select-Then-Compress)}

\setcounter{theorem}{5}
\begin{theorem}[Select-then-compress decomposition]
For every feasible $S$, every compressor $C_B$, and every maximizer
$S_\star$,
\[
\varepsilon_{\mathrm{stc}}(S;C_B)
=
\varepsilon_{\mathrm{omit}}(S)
+
\varepsilon_{\mathrm{comp}}(S;C_B).
\label{eq:stc-decomp}
\]
On the restated-commitment instance there is a surface compressor
under $B=K$ with direct-summary value at most $(1/K)\,f(S_\star)$,
while certified select-then-compress attains $f(S_\star)$.
\end{theorem}

\emph{Identity.} By definition
$\varepsilon_{\mathrm{stc}}=f(S_\star)-\tilde f(S;C_B)$ and
$\tilde f(S;C_B)=\MI(Z;C_B(Y_S))$. The data-processing
inequality gives $\tilde f(S;C_B)\le f(S)=\MI(Z;Y_S)$ because $C_B(Y_S)$ is a
(possibly randomised) function of $Y_S$. Rearranging yields
\[
f(S_\star)-\tilde f(S;C_B)
=
\bigl(f(S_\star)-f(S)\bigr)
+
\bigl(f(S)-\tilde f(S;C_B)\bigr),
\]
which is \cref{eq:stc-decomp}. Whenever a query level returns an
optimal $S$ (\cref{thm:copy-exact,thm:audit,thm:mixed}), the first
summand vanishes and the select-then-compress error equals the
compression error alone.

\emph{Direct summary meets the surface omission bound.} Reuse the
ground set and disjoint spans of \cref{thm:class-bound}: $K$
restatements of one shared fair bit and $K$ private facts, every
singleton equal to $\ln 2$. Fix $B=K$ and an item-word encoding in
which each candidate fact has one output token and the compressor can emit at most one such token
per selected item. Consider a deterministic compressor whose choice
of which item-facts to emit is a function of the surface record $\mathcal D$
alone; it may encode the selected facts but does not combine them into
new facts. This choice is itself a surface coordinator on the induced
$K$-set of item-words.
\Cref{thm:class-bound} therefore bounds its value by
$\tilde f(E;C_B^{\mathrm{surf}})\le\ln 2=(1/K)f(S_\star)$.
Its direct-summary information loss is at least
$(1-1/K)f(S_\star)$, the same unavoidable loss as surface selection
on this instance. The same construction with the pairwise-recap menu of
\cref{def:linear-alarms} replaces $1/K$ by $r/K$ for every
compressor that is a function of the complete pairwise table of
word-level items (\cref{thm:linear-downie}).

\emph{Select-then-compress recovers the optimum.} On the same copy
instance, Algorithm~1 and its copy branch return $K$ independent facts
(\cref{thm:copy-exact}). Compressing each fact to one word
under $B=K$ is lossless for those $K$ bits, so
$\tilde f(S_\star;C_B)=K\ln 2=f(S_\star)$ and both error terms are
zero. On the recap menu the audit returns a basis plus unused facts
(\cref{thm:audit}); the same one-word-per-bit compressor under
$B=K$ again preserves $K\ln 2$. Exact tables for $K\in\{2,3,4,6\}$
and the $r{=}3$ menu are reported in \cref{sec:exact-stc}.
$\blacksquare$

The hypothesis is used in the pair-kind step: an item that reads both
a $W$- and an $A$-coordinate (a recap of a restated commitment) can
form a PARTIAL pair with a member of its copy block; the consistency
check then rejects and Algorithm~1 proceeds to its audit branch.

\subsection{A Case Where Span Coverage Is Exact}

The lower bounds above show where surface rules fail. The next result
marks the opposite case. When every message either names the true
entity or says nothing about it, the information in a window depends
only on how many entities it covers, so greedy span coverage coincides
with marginal-gain greedy on $f$; it does not generally coincide with
CE's proposal-order audit.

\setcounter{theorem}{6}
\begin{theorem}[Identity-or-miss property ($\Delta=0$)]
\label{thm:identity-miss}
Suppose $\Theta$ is degenerate, $X$ takes values in a finite set $V$
with prior $q$, and every item $e$ is a noiseless identity-or-miss
mention of $F_e\subseteq V$. Then $f(S)=\gamma(S)=\Phi_q(U(S))$
for every $S$, so $\Delta(p,R)=0$. If $q$ is uniform, greedy span
coverage is the marginal-gain greedy rule for $f$ (ties excepted).
\end{theorem}

Write $U=U(S)=\bigcup_{e\in S}F_e$. The observation of item $e$ is
$Y_e=X$ on $\{X\in F_e\}$ and a single \texttt{MISS} symbol otherwise.
On the event $\{X\in U\}$ at least one coordinate of $Y_S$ equals $X$,
so $X$ is a function of $Y_S$. On $\{X\notin U\}$ every coordinate is
\texttt{MISS}, so $Y_S$ is constant and the posterior is $q$ restricted
to $V\setminus U$. Therefore $Y_S$ is informationally equivalent to
the identity-or-miss observation of $U$, which is the definition of
$\Phi_q(U)$. The latent is $(X,\Theta)$ with $\Theta$ degenerate, so
$f(S)=\MI(X;Y_S)=\Phi_q(U)=\gamma(S)$. Every feasible $S$ with
$f(S)>0$ has $\gamma(S)/f(S)=1$, hence $\Delta(p,R)=0$.

Let $q$ be uniform on $|V|=n$ cells and let $k=|U|$. Then
\begin{equation}
    \Phi_q(U)
    \;=\;
    \log n
    \;-\;
    \frac{n-k}{n}\log(n-k)
\end{equation}
for $k<n$ and $\log n$ for $k=n$. This depends on $U$ only through
$k$. The map $k\mapsto \Phi_q$ is strictly increasing on
$\{0,\ldots,n\}$. For fixed $k$, the increment
$\Phi_q(k+t)-\Phi_q(k)$ is strictly increasing in $t\in\{0,\ldots,n-k\}$.
Hence at any prefix with union $U$, maximizing $|F_e\setminus U|$
among $S\cup\{e\}\in\mathcal{F}$ is the same as maximizing
$\MI(X;Y_e\mid Y_S)$. Ties among equal $t$ do not change $\Phi_q$.
Greedy span coverage stops when no remaining element adds a cell, which
is exactly when the conditional mutual information is $0$. Hence greedy
span coverage is the marginal-gain greedy rule for $f$. It need not
equal CE's proposal-order audit, which accepts any positive marginal
gain in its scan order rather than maximizing each marginal.
$\blacksquare$

\subsection{Submodularity}

\begin{assumption}[Conditional independence of candidate elements]
For the ground set $E$ and every
$S\subseteq E$, including sets larger than $K$,
$p(y_S\mid x,\theta,S)=\prod_{e\in S}
p(y_e\mid x,\theta,e)$.
\end{assumption}

\begin{fact}[Submodularity of information gain]
Under the assumption above, $f(S)=\MI(X,\Theta;Y_S)$ is monotone
non-decreasing and submodular on $E$ \citep{krauseguestrin2005uai}.
\end{fact}

Monotonicity: for $A\subseteq B\subseteq E$,
$f(B)-f(A)=\MI(Z;Y_{B\setminus A}\mid Y_A)\ge 0$. For submodularity,
fix $A\subseteq B\subseteq E$ and $e\notin B$. Under conditional
independence, $Y_e\indep Y_{B\setminus A}\mid Z$, so
$\MI(Z;Y_e\mid Y_A)\ge \MI(Z;Y_e\mid Y_B)$ by
\citet[Proposition~2]{krauseguestrin2005uai} with $Z=(X,\Theta)$. Discrete
greedy under the cardinality constraint $|S|\le K$ is then a
$(1-1/e)$-approximation \citep{nemhauser1978submodular}.

\section{Budget scan on an exact-oracle environment}
\label{sec:app-e1}

\begin{figure}[t]
\centering
\includegraphics[width=\linewidth]{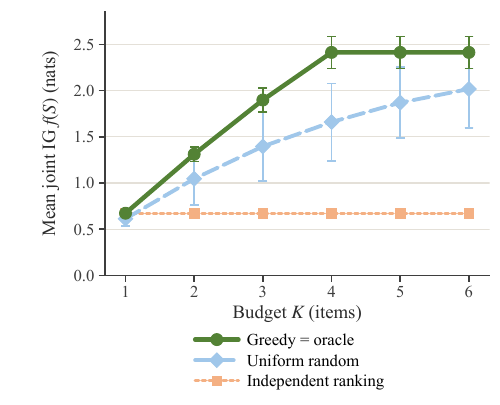}
\Description{Mean joint information gain versus exploration budget for greedy, independent, random, and oracle.}
\caption{E1 ($200$ trials/point; bars are $\pm1$ std). Independent flatlines after
$K=1$; greedy tracks the oracle until all $M=4$ switches are covered.
Independent is flat at $0.6732$ nats for every $K\ge1$; greedy
saturates at $2.4142$ nats ($K=4$).}
\label{fig:e1-curve}
\end{figure}

This environment, labelled E1 in the code, shows the surface failure
in its simplest form. Each of $M{=}4$ independent binary switches is
reported by several items. Ranking items by their individual
information gain keeps items that report the same switch, so the
retained value stops growing after the first slot. Greedy selection on
the joint value covers a new switch with each slot until all four are
covered (\cref{fig:e1-curve}).

\section{Reproducibility: priors, channels, seeds, metric type}
\label{sec:app-repro}

This section lets a reader rerun every exact-oracle result. The names
in the tables follow the code release. Besides the constructions of
the main text, the code contains the switch environment of
\cref{sec:app-e1}, two grid maps with line-of-sight mentions (E6), and
distributed assignment rounds (DSGA). These additional environments
check the surface results on other kernels, and the main text does not
rely on them.

Every headline run uses seed $20260826$ except the $40$-map ensemble
($20260830$). Assignment ties use a strict-greater comparison: among
equal scores, the first pair in lexicographic order
$(\texttt{str}(k),\text{menu index of }a)$ wins. Independent top-$K$
sorts by decreasing IG then $\texttt{str}(k)$; exclusive ranking adds
$\texttt{str}(a)$ as a secondary key. Jaccard independent uses that
ranking and skips an item whose span Jaccard (union of mentioned slots
over $\theta$) with any chosen item exceeds $\tau{=}0.5$. Coverage greedy
maximizes newly covered span cells; ties break by $\texttt{str}(a)$ then
$\texttt{str}(k)$. Algorithm~1 stops at non-positive $\Delta\mathrm{IG}$.
MAP returns $\texttt{np.argmax}$ of the C-order $(x,\theta)$ table.
The code in the supplementary zip keeps its original identifiers
(\texttt{fov}, \texttt{pose}, \texttt{door}); they map one-to-one onto
span, item, and slot-validity bit as used in the text.

\begin{table*}[t]
\centering
\small
\caption{Headline configurations. ``Exact $f$'' is expected mutual
information by enumeration of the joint table. MAP is Monte Carlo over
sampled latents and observations.}
\label{tab:repro}
\begin{tabularx}{\textwidth}{@{}l
  >{\raggedright\arraybackslash}p{0.24\textwidth}
  >{\raggedright\arraybackslash}X
  >{\raggedright\arraybackslash}p{0.28\textwidth}@{}}
\toprule
Env & Prior $q_0(x,\theta)$ & Channel & Metric type \\
\midrule
E1 & $X$ dummy; $\Theta_m\sim\mathrm{Bern}(p_m)$,
  $p_m\sim\mathrm{Unif}[0.15,0.85]$ independent &
  BSC on switch $m$, $\varepsilon=0$ (default), $\varepsilon=0.1$
  (matroid restriction) &
  $f$ exact over $200$ sampled priors \\
Restatement collision & $X$ dummy; $K$ independent fair bits &
  noiseless restatement of bit $0$ ($8$ disjoint span cells); noiseless
  fact of bit $i$ ($1$ cell) &
  $f$ exact; one instance per $K\in\{2,3,4\}$ \\
Interpolation & same $R$ as restatement collision, $K{=}4$; $n$
  restatements share bit~$0$, remaining restatements private &
  same noiseless spans; only restatement--bit coupling changes &
  $f$ exact; $n=0,\ldots,4$; $\Phi$ on dummy cells reported separately \\
Identity-or-miss & $X$ uniform on $6$ entities; $\Theta$ degenerate &
  noiseless identity-or-miss mention of each span &
  $f$ exact; $\Delta$ enumerated over feasible sets \\
XOR + private & $X$ uniform on $\{0,1\}^3$; $\Theta$ degenerate &
  noiseless $Y_1{=}A$, $Y_2{=}B$, $Y_3{=}A{\oplus}B$, $Y_4{=}C$; $K{=}3$ &
  $f$ exact; Downie wastes the XOR slot (ratio $2/3$) \\
Pairwise-recap menu & $X$ uniform on $\{0,1\}^{r+K-r}$; $\Theta$ degenerate &
  noiseless restatement per atom and GF(2) recap per pair; noiseless
  unused facts; $K=r(r+1)/2$ ($K{=}6$ at $r{=}3$) &
  $f$ exact; Downie ratio $r/K=1/2$; complete nonempty menu is the
  densest special case \\
E6 & $X$ uniform on $43$ (Map A) or $51$ (Map B) free slots; $\Theta$
  uniform on $8$ slot-validity configurations; $X\indep\Theta$ &
  line-of-sight mention model on the grid, range $4.5$, span $\le 8$
  slots, $\varepsilon=0.05$ mix with uniform, else \texttt{MISS} &
  $f$ exact (deterministic on each map); MAP on $X$ MC $n=200$;
  aligned $\Delta$ enumerated over item sets; $40$-map ensemble
  seed $20260830$ (test and Algorithm~1 only, not $\Delta$) \\
E6 noiseless & same Map A grid; validity bits known; $\Theta$ degenerate &
  noiseless line-of-sight, span cap $64$ (no alphabet truncation) &
  $f$ exact; aligned $\Delta$ enumerated \\
\bottomrule
\end{tabularx}
\end{table*}

\begin{table*}[t]
\centering
\small
\caption{What each experiment is a test of.}
\label{tab:exp-scope}
\begin{tabularx}{\textwidth}{@{}>{\raggedright\arraybackslash}p{0.12\textwidth} >{\raggedright\arraybackslash}p{0.42\textwidth} >{\raggedright\arraybackslash}X@{}}
\toprule
Exp. & Tests & Does not test \\
\midrule
E1 & named collision of singleton $\MI$ vs team-conditioned greedy;
  matroid $\tfrac12$ on restricted access &
  topic spans \\
Restatement collision & exclusive, Jaccard, and coverage on disjoint
  restatement spans with a shared bit; ratio $1/K$; random
  expected ratio $1/K+(K-1)/(2K)$ &
  a map where mentioned slots track $X$ \\
Interpolation & coverage ratio on a \emph{fixed} $R$ as $n$ items
  restate bit~$0$; dummy-cell $\Phi$ stays large; copy test accepts
  every $n$; random beats surface from $n=2$ &
  $\Delta=0$ (that is aligned identity-or-miss, not independent bits) \\
Identity-or-miss & $\Delta=0$; coverage equals marginal-gain greedy
  (PARTIAL, not COPY, so the certified selector does not branch on it);
  exclusive still loses $12.9\%$ on six entities and $11.2\%$ on the
  noiseless first map &
  unknown slot validity or mention noise \\
XOR triple & pairwise INDEP, representative sum fails, Algorithm~1
  uses its audit branch and attains $f=2\ln 2$; with a private fourth fact Downie
  wastes $K$ (ratio $2/3$); pairwise-recap menu $r=3$ has Downie
  ratio $1/2$ and random $0.825$ &
  a topic-span map \\
E6 & Topic spans: coverage tracks $f$, exclusive collides;
  aligned $\Delta$ is $0.70$/$1.36$; test fails on $0/40$ maps; Downie
  pairwise matches greedy $f$; the audit branch of Algorithm~1 keeps that proposal &
  a claim that $\Delta\approx 0$ on those maps; a deployed LLM \\
DSGA rounds & clustered corridor rounds reproduce exclusive $f$
  ($0.528$/$0.624$/$0.558$); spread rounds recover nearly greedy &
  a new distributed algorithm; Algorithm~1 does not modify DSGA \\
\bottomrule
\end{tabularx}
\end{table*}

\section{Natural-language experiments with LLM agents}
\label{sec:app-llm}

The proofs concern generative models of context items, and they leave
three questions about real language models open. The first is whether
agents with append memory write the two structures the theorems are
about, restated commitments and pairwise recaps, when nobody asks them
to (\cref{sec:app-e7}). The second is whether a prompted language model
can stand in for the pairwise oracle that labels a pair as
\textsc{copy}, \textsc{indep}, or \textsc{partial}, and with what error
(\cref{sec:app-judge}). The third is whether the agent keeps the
commitments it was given when its window is refilled by the surface
rules of \cref{cor:class-members} or by Algorithm~1 with that judge
(\cref{sec:app-retention}). These experiments do not prove the
theorems again. The theorems decide what the experiments measure.

\textbf{Models And Roles.}
Two open-weight reasoning models are used throughout,
\texttt{minimax-m2.7} and \texttt{qwen3.8-27b}, served locally at
temperature~$0$. Whenever a model acts (writes turns, or is the agent
whose window is refilled), the \emph{other} model is the judge that
labels its sentences or classifies pairs. A model never grades its own
output in any number below; a ten-trajectory self-judge control is
reported separately. Reasoning tokens are never pasted into a window
or scored; only the visible answer is used.

\subsection{Do Agents Write Recaps On Their Own?}
\label{sec:app-e7}

\textbf{Design.}
The agent is a plain LLM with free-form replies and append memory:
the whole history is in context at every turn, nothing is injected
and nothing is dropped. A scripted user in three domains (an internal
report, a work trip, a payments refactor) states eight requirements
\emph{once each}, asks progress questions (``where are we?'', ``can
you check the plan is consistent?''), pastes tool output, and changes
one requirement half-way. The user never restates a requirement, so
every restatement and every recap in the transcript is the agent's
own. Three seeds per domain give $9$ transcripts of $24$ turns per
agent. The other model labels every agent sentence as
\textsc{restatement} (re-says one earlier requirement),
\textsc{pair\_check} (relates two or more requirements: compatibility,
ordering, ``since $A$, $B$''), \textsc{new\_info}, or \textsc{other},
with the requirement ids involved. Sentences that merely echo an id
the user stated \emph{in the same turn} are excluded from the
restatement and pair-check counts; only later mentions count. For
every \textsc{pair\_check} sentence, the formal pair judge of
\cref{sec:app-judge} classifies it against each requirement it
mentions.

\begin{figure*}[t]
\centering
\includegraphics[width=\textwidth]{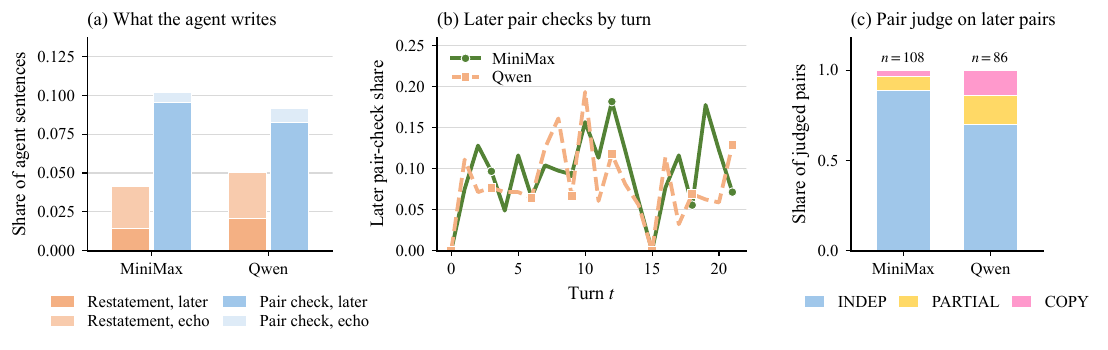}
\Description{Three panels on agent-written transcripts. Panel a shows the share of sentences that are later restatements, later pair checks, or same-turn echoes, for MiniMax and Qwen. Panel b shows the later pair-check share across turns. Panel c shows the pair-judge mix of INDEP, PARTIAL, and COPY on later pair-check pairs, with n equal to 108 and 86.}
\caption{Agent-written transcripts, nine per model.
(a)~Later mentions and same-turn echoes, as a share of agent sentences.
(b)~Later pair-check share by turn.
(c)~Pair-judge verdicts on later pair-check pairs.}
\label{fig:e7}
\end{figure*}

\textbf{Result.}
Both agents write pair checks in about one sentence in ten, at a
steady rate from the second turn on (\cref{tab:e7,fig:e7}), and $69$ of $92$ (MiniMax) and $33$ of $56$ (Qwen) later pair checks
relate two or three requirements---the arity of the pairwise-recap
menu of Theorem~2, not a full recap. The formal pair judge calls
$89\%$ (MiniMax) and $70\%$ (Qwen) of the (pair-check, input) pairs
\textsc{indep}: the agent's own consistency checks look pairwise new.
That is the premise of Theorem~2.
Restatement crowding, the premise of \cref{thm:class-bound}, is
weaker in these transcripts: about one sentence in twenty restates,
no requirement is restated more than twice, and a $K{=}8$ append
window holds on average $3.7\%$ (MiniMax) and $9.0\%$ (Qwen)
redundant agent turns. We report both readings: recaps arise on their
own, and heavy restatement does not.

\begin{table}[t]
\captionsetup{position=bottom}
\centering
\small

\begin{tabular}{@{}lcc@{}}
\toprule
 & MiniMax & Qwen \\
\midrule
Agent sentences & $964$ & $677$ \\
\quad \textsc{pair\_check} share & $0.102$ & $0.092$ \\
\quad \textsc{restatement} share & $0.041$ & $0.050$ \\
Later pair checks: $2$--$3$ ids / $\ge 4$ ids & $69$ / $23$ & $33$ / $23$ \\
Pair-check pairs judged \textsc{indep} & $96/108$ & $60/86$ \\
Max restatements of one requirement & $2$ & $2$ \\
Redundant share of a $K{=}8$ append window & $0.037$ & $0.090$ \\
\bottomrule
\end{tabular}
\caption{Agent-written transcripts. Agent sentences over $9$ transcripts per model, labelled
by the other model. ``Later'' excludes same-turn echoes of the user.
Pair-check pairs are classified by the formal pair judge.}
\label{tab:e7}
\end{table}

\subsection{A Language Model As The Pairwise Oracle}
\label{sec:app-judge}

Algorithm~1 needs the pair kind (\textsc{copy}, \textsc{indep}, or
\textsc{partial}, from whether the pairwise $f$ equals the larger
singleton, the sum, or neither), a singleton
score to drop zero-entropy items, and one joint verdict on the block
representatives. We replace each by a prompted classification (prompts
in \cref{sec:app-prompts}) and measure the replacement before using
it. The oracle set is $63$ instances with $1{,}138$ labelled pairs
($154$ \textsc{copy}, $906$ \textsc{indep}, $78$ \textsc{partial}):
the eleven instances of the main text plus seeded copy, recap, mixed
copy-and-recap, and identity-or-miss families whose texts are drawn
from the retention task's own requirement, restatement, recap, and
tool-noise pools. Few-shot examples in the prompt come from an
unrelated domain (receipts, a meeting, a parcel). Instances are split
$30$ dev / $33$ test by seed; only test numbers are reported, on
distinct text pairs (instances reuse texts, so per-instance counts
would inflate \textsc{indep}). The thresholds reported for this
pilot are kind agreement with the oracle $\ge 0.9$, and agreement of
Algorithm~1's \emph{branch} (copy versus audit) with the oracle
branch $\ge 0.9$, both on the copy/recap/XOR families. These are
prompted text classifications; agreement with the oracle labels
measures how closely the judge approximates the exact oracle on these
instances.

\begin{table}[t]
\captionsetup{position=bottom}
\centering
\small
\setlength{\tabcolsep}{4pt}

\begin{tabular}{@{}llcc@{}}
\toprule
Family & Judge & Kind agreement & Branch \\
\midrule
\multirow{2}{*}{copy / recap / XOR}
 & MiniMax & $0.952$ $[0.925,0.970]$ & $26/26$ \\
 & Qwen    & $0.994$ $[0.980,0.998]$ & $26/26$ \\
\multirow{2}{*}{identity-or-miss}
 & MiniMax & $0.395$ $[0.264,0.544]$ & $0/7$ \\
 & Qwen    & $0.767$ $[0.623,0.868]$ & $0/7$ \\
\bottomrule
\end{tabular}
\caption{Judge pilot, test half. Kind agreement with Wilson $95\%$
intervals on distinct pairs; branch agreement per instance.
Identity-or-miss is listed separately: its \textsc{partial} pairs are
a property of $f$ that no text judge is asked to serve.}
\label{tab:judge}
\end{table}

\Cref{tab:judge}. On the task families ($355$ distinct pairs, $26$
instances) both judges pass the kind gate including the lower Wilson
bound; the misclassification rate $\hat\eta$ is $0.048$
$[0.030,0.075]$ for MiniMax and $0.006$ $[0.002,0.022]$ for Qwen, and
on true \textsc{copy} pairs it is $2/27$ for both. Branch agreement is
$26/26$ for both (Wilson lower bound $0.871$). Inter-judge Cohen's
$\kappa$ is $0.749$; the disagreements are $15$ of $328$
\textsc{indep} pairs that MiniMax calls \textsc{copy} or
\textsc{partial}. One wrong pair in a copy instance breaks the
partition and sends the dispatcher to the audit branch. On the
identity-or-miss family ($43$ pairs, $7$ instances), agreement is lower
because \cref{thm:identity-miss} is a kernel test on the spans rather
than a text-overlap judgement, and the retention task contains no
identity-or-miss items.

\textbf{Exploratory Noisy-Oracle Stress Tests.}
A frozen synthetic parity-cycle stress test complements the
natural-language judge study. On 30 contexts whose pairwise labels conceal a higher-order
dependency, MiniMax produced no false certificates (0/30; one-sided
exact 95\% upper bound $9.5\%$), whereas Qwen produced 14/30. Pair-label
accuracy was 60/90 for MiniMax and 72/90 for Qwen; joint-label accuracy
was 29/30 and 6/30, respectively.

A separate two-judge gate tested $60$ frozen false-certificate cases.
It recorded $10/60$ false acceptances (one-sided exact 95\% upper bound
$26.6\%$): MiniMax accepted $12/60$ and Qwen $30/60$. On $60$ additive
positive controls, the gate accepted $53/60$; parsing coverage was
$96.0\%$ and $99.2\%$, respectively. The main text reports these
per-judge counts (\cref{sec:query-ablation}); raw outputs and the
request ledger are archived with the experimental records.

Separate controls are not pooled with this stress test. On a later
independent-fact encoding, both judges accepted all 30 positive contexts.
On a 12-positive/12-negative conversation-style set, neither judge made
a false acceptance and each accepted all 12 positive contexts. An earlier
independent-fact encoding repeated shared setup text in every message and
passed a strict two-judge gate on only 1/30 cases; inspection identified
that repeated setup as a confound. Together, the controls show that judge outcomes depend on how the
information structure is expressed. The parity-cycle manifest and raw
predictions are archived with the experimental records.

\subsection{Exact Values On The Copy And Recap Constructions}
\label{sec:app-exact-tables}
The two tables below list the exact values behind the copy and recap
constructions of the main text, so that every ratio can be checked by
hand.

\begin{table}[h]
\captionsetup{position=bottom}
\centering
\small
\setlength{\tabcolsep}{3.5pt}

\begin{tabular}{@{}lcccc@{}}
\toprule
$K$ & Optimum & Surface & Random $\mathbb{E}[f]$ & Certified \\
\midrule
$2$ & $1.386$ & $0.693$ ($0.500$) & $1.040$ ($0.750$) & $1.386$ ($1$) \\
$3$ & $2.079$ & $0.693$ ($0.333$) & $1.386$ ($0.667$) & $2.079$ ($1$) \\
$4$ & $2.773$ & $0.693$ ($0.250$) & $1.733$ ($0.625$) & $2.773$ ($1$) \\
\bottomrule
\end{tabular}
\caption{Restated commitments (exact $f$ in nats; ratio to the
optimum in parentheses). Surface = exclusive, Jaccard, and coverage. Cited from
\cref{sec:exact}.}
\label{tab:fov-collision}
\end{table}

\begin{table}[h]
\captionsetup{position=bottom}
\centering
\small
\setlength{\tabcolsep}{3.5pt}

\begin{tabular}{@{}lcccc@{}}
\toprule
Instance & $B$ & Optimum & Direct & STC \\
\midrule
Copy $K{=}2$ & $2$ & $1.386$ & $0.693$ ($0.500$) & $1.386$ ($1$) \\
Copy $K{=}3$ & $3$ & $2.079$ & $0.693$ ($0.333$) & $2.079$ ($1$) \\
Copy $K{=}4$ & $4$ & $2.773$ & $0.693$ ($0.250$) & $2.773$ ($1$) \\
Copy $K{=}6$ & $6$ & $4.159$ & $0.693$ ($0.167$) & $4.159$ ($1$) \\
Recap $r{=}3$, $K{=}6$ & $6$ & $4.159$ & $2.079$ ($0.500$) & $4.159$ ($1$) \\
\bottomrule
\end{tabular}
\caption{Select-then-compress on exact menus (nats; ratio in
parentheses). Direct = weak compressor on the full menu; STC =
certified then the same compressor. Same final $B$. Cited from \cref{sec:exact-stc}.}
\label{tab:select-compress}
\end{table}

\textbf{Exact-Oracle Scaling Check.}
We evaluated $100$ randomized encodings per frozen parameter cell using
an exact GF(2)-rank oracle. The copy family covers
$K\in\{2,3,4,6,8,12\}$ (six cells); the recap family covers $13$
$(r,K)$ cells for $r\in\{2,3,4,5,6\}$, including the complete
nonzero-mask menu $(r,K)=(6,63)$. In total, the sweep contains $600$
copy and $1{,}300$ recap instances. Surface selection attains $1/K$
on copies, while exact pairwise copy recovery and the certificate
attain $1$. On recap menus, surface selection and the fixed worst-case
pairwise tie order attain $r/K$; the joint certificate rejects each
rank-deficient menu and the audit reaches the exact optimum. All $1{,}900$
instances (7,600 selector-instance outcomes across four arms) matched
these predicted ratios. This is a computational check
of the stated finite constructions under exact queries, not a test of
noisy judges or of kernels outside the analyzed families. The generator
is \texttt{exact\_oracle\_sweep.py} in the code archive.

\subsection{Multi-Turn Retention Under Window Selection}
\label{sec:app-retention}

\begin{table}[h]
\captionsetup{position=bottom}
\centering
\small
\setlength{\tabcolsep}{3pt}

\begin{tabular}{@{}llcc@{}}
\toprule
Level & Policy & Recall & Calls/turn \\
\midrule
\multirow{7}{*}{Surface}
 & append            & $0.586$ / $0.284$ & $1.02$ / $1.02$ \\
 & Jaccard de-dup    & $0.636$ / $0.339$ & $1.02$ / $1.03$ \\
 & random            & $0.648$ / $0.391$ & $1.01$ / $1.02$ \\
 & MMR$^\dagger$     & -- / $0.457$ & -- / $1.02$ \\
 & memory stream$^\dagger$ & -- / $0.501$ & -- / $1.76$ \\
 & relevance         & $0.846$ / $0.391$ & $1.75$ / $1.77$ \\
 & state carry-over  & $0.676$ / $0.793$ & $1.00$ / $1.01$ \\
\midrule
\multirow{4}{*}{Summary}
 & summary           & $0.924$ / $0.492$ & $2.05$ / $1.94$ \\
 & rolling summary   & $0.947$ / $0.669$ & $2.04$ / $1.96$ \\
 & stepwise summary$^\dagger$ & -- / $0.913$ & -- / $2.08$ \\
 & budget-matched & $0.945$ / $0.656$ & $5.43$ / $4.88$ \\
\midrule
Pairwise & Downie pairwise$^\dagger$ & -- / $0.677$ & -- / $5.73$ \\
\midrule
Joint & \textbf{certified} & $\mathbf{0.980}$ / $\mathbf{0.984}$ & $6.89$ / $6.53$ \\
\bottomrule
\end{tabular}
\caption{Controllable high-interference retention at $K{=}6$,
$\rho{=}0.5$. Mean commitment recall and LLM calls per turn
(MiniMax / Qwen agent), $n{=}30$ trajectories
($^\dagger$Qwen agent only). Supporting mechanism evidence for \cref{sec:retention-brief}.}
\label{tab:retention}
\end{table}

\begin{table}[h]
\captionsetup{position=bottom}
\centering
\small
\setlength{\tabcolsep}{3.2pt}

\begin{tabular}{@{}llcccc@{}}
\toprule
$K$ & $\rho$ & Relevance & Summary & Downie & Certified \\
\midrule
$6$ & $0.00$ & \textbf{1.000} & $0.989$ & \textbf{1.000} & \textbf{1.000} \\
$6$ & $0.25$ & $0.469$ & $0.740$ & $0.619$ & \textbf{0.967} \\
$6$ & $0.50$ & $0.383$ & $0.700$ & $0.539$ & \textbf{0.978} \\
$6$ & $0.75$ & $0.345$ & $0.597$ & $0.503$ & \textbf{0.967} \\
\midrule
$12$ & $0.00$ & \textbf{1.000} & $0.961$ & \textbf{1.000} & \textbf{1.000} \\
$12$ & $0.25$ & $0.754$ & $0.852$ & $0.697$ & \textbf{1.000} \\
$12$ & $0.50$ & $0.590$ & $0.813$ & $0.708$ & \textbf{0.998} \\
$12$ & $0.75$ & $0.527$ & $0.691$ & $0.661$ & \textbf{0.994} \\
\bottomrule
\end{tabular}
\caption{Recall versus interference rate $\rho$ (Qwen, $n{=}12$).
Bold is the best mean in the row. Certified stays in $0.97$--$1.00$.
Its gap over relevance grows from $0$ to $0.62$ at $K{=}6$ and to
$0.47$ at $K{=}12$.}
\label{tab:c2-mechanism}
\end{table}

\textbf{Task.}
An agent tracks standing requirements of a report from its context
window alone. Six atoms $A$--$F$: $A$--$D$ arrive at $t{=}0$, $E$ and
$F$ at $t{=}12$, over $T{=}30$ turns. Every other turn is, with
probability $\rho/2$ each, a paraphrased restatement of
one earlier atom or a pairwise recap of two (``the budget-table
requirement is compatible with the Friday-deadline requirement''),
and otherwise a tool-noise line (a jammed printer, a Wi-Fi password).
At each turn the agent reads a window of $K$ messages and must emit
a JSON object listing the atom ids the window evidences; a legend maps
ids to wording and is declared not to be evidence. The arrival
sequence depends only on the seed and trajectory index, so every
(agent, policy) pair sees the same transcript: a paired design.
$\rho\in\{0,0.5\}$ and $K\in\{6,8\}$; $K{=}6{=}r$ is the regime of the
theorems, where any restatement or recap that occupies a slot
displaces an atom, and $K{=}8$ leaves two spare slots.

\textbf{Policies.}
\texttt{append}; \texttt{state} (last turn's JSON pinned to the head
of an append window); \texttt{relevance} (drop items whose singleton
score is $\le 3/10$, then append---the surface coordinator of
\cref{cor:class-members} with singleton scores); \texttt{jaccard}
(token-Jaccard de-duplication at $\tau{=}0.5$); \texttt{random};
three summarisers---\texttt{summary} (re-summarise the last $12$
dropped lines each turn), \texttt{summary-rolling} (recursive summary
of the previous summary plus newly dropped lines, no source cap), and
\texttt{summary-matched} (the rolling summariser given $4$ calls per
turn as map-reduce, the budget taken from Algorithm~1's
measured cost minus the actor call); and \texttt{alg2}, the
implementation of CE. The
\texttt{alg2} policy is Algorithm~1 restricted to the branches the
judge can serve: singleton scores drop zero-entropy items before any
pairwise query (\cref{thm:copy-exact} permits it); pairwise kinds and
union-find give the blocks and one maximum-score representative per
block; the copy test's joint verdict on the representatives selects
either cluster assignment or the audit branch of Algorithm~1, whose basis scan and refill
use the joint verdict as the gate for ``gain $>0$''. A failed judge
call never drops an item and never counts as \textsc{indep}. Judge
verdicts are cached by text; the reported cost is the deployment
count, i.e.\ every query a fresh trajectory would have to make.

\textbf{Metrics.}
Mean structured commitment-evidence recall of the true atom set in the
agent's \texttt{confirmed} field over the $30$ turns (main), recall after
$E$ and $F$ arrive
(late), exact-match rate, and LLM calls per turn split into actor,
summariser, pairwise, singleton, and joint. Differences to
\texttt{alg2} are paired over trajectories: bootstrap $95\%$ intervals
($B{=}2000$) and sign-flip $p$-values, Holm-corrected within each
(agent, metric) family. Precision is $1.000$ for every policy: the
agents never confirm an atom the window did not evidence, so the
whole effect is in what the window retains.

\begin{table*}[t]
\centering
\small
\setlength{\tabcolsep}{4pt}
\caption{Retention at $K{=}6$, $\rho{=}0.5$ (theorem regime). Mean
recall, late recall, LLM calls per turn (deployment count), and the
paired difference in mean recall \texttt{alg2}~$-$~policy with
bootstrap $95\%$ CI and Holm-corrected sign-flip $p$. $n{=}30$
trajectories per cell. The four rows marked
$^\dagger$ were run for the Qwen agent only. $\ast$: on the recall-versus-cost Pareto front.}
\label{tab:retention-k6}
\begin{tabular*}{\textwidth}{@{\extracolsep{\fill}}l rrr l rrr l@{}}
\toprule
 & \multicolumn{4}{c}{MiniMax agent, Qwen judge} & \multicolumn{4}{c}{Qwen agent, MiniMax judge} \\
\cmidrule(lr){2-5}\cmidrule(lr){6-9}
Policy & recall & late & calls & $\Delta$ recall [CI], $p$ & recall & late & calls & $\Delta$ recall [CI], $p$ \\
\midrule
\texttt{alg2}            & $0.980^\ast$ & $0.967$ & $6.89$ & --- & $0.984^\ast$ & $0.974$ & $6.53$ & --- \\
\texttt{stepwise-summary}$^\dagger$ & --- & --- & --- & --- & $0.913^\ast$ & $0.907$ & $2.08$ & $0.071$ $[0.040,0.104]$, $.006$ \\
\texttt{state}           & $0.676^\ast$ & $0.570$ & $1.00$ & $0.304$ $[0.280,0.330]$, $.004$ & $0.793^\ast$ & $0.733$ & $1.01$ & $0.191$ $[0.096,0.295]$, $.006$ \\
\texttt{summary-rolling} & $0.947^\ast$ & $0.919$ & $2.04$ & $0.033$ $[0.009,0.062]$, $.015$ & $0.669$ & $0.596$ & $1.96$ & $0.316$ $[0.274,0.359]$, $.006$ \\
\texttt{summary-matched} & $0.945$ & $0.926$ & $5.43$ & $0.035$ $[0.014,0.056]$, $.005$ & $0.656$ & $0.608$ & $4.88$ & $0.329$ $[0.291,0.365]$, $.006$ \\
\texttt{summary}         & $0.924$ & $0.877$ & $2.05$ & $0.056$ $[0.038,0.074]$, $.004$ & $0.492$ & $0.351$ & $1.94$ & $0.493$ $[0.452,0.532]$, $.006$ \\
\texttt{downie-pairwise}$^\dagger$ & --- & --- & --- & --- & $0.677$ & $0.551$ & $5.73$ & $0.307$ $[0.235,0.385]$, $.006$ \\
\texttt{relevance}       & $0.846^\ast$ & $0.785$ & $1.75$ & $0.135$ $[0.110,0.159]$, $.004$ & $0.391$ & $0.231$ & $1.77$ & $0.594$ $[0.544,0.637]$, $.006$ \\
\texttt{memstream}$^\dagger$ & --- & --- & --- & --- & $0.501$ & $0.367$ & $1.76$ & $0.483$ $[0.414,0.551]$, $.006$ \\
\texttt{random}          & $0.648$ & $0.515$ & $1.01$ & $0.333$ $[0.311,0.353]$, $.004$ & $0.391$ & $0.250$ & $1.02$ & $0.594$ $[0.561,0.629]$, $.006$ \\
\texttt{jaccard}         & $0.636$ & $0.527$ & $1.02$ & $0.344$ $[0.322,0.366]$, $.004$ & $0.339$ & $0.232$ & $1.03$ & $0.646$ $[0.615,0.675]$, $.006$ \\
\texttt{mmr}$^\dagger$   & --- & --- & --- & --- & $0.457$ & $0.327$ & $1.02$ & $0.528$ $[0.461,0.589]$, $.006$ \\
\texttt{append}          & $0.586$ & $0.469$ & $1.02$ & $0.394$ $[0.367,0.424]$, $.004$ & $0.284$ & $0.185$ & $1.02$ & $0.701$ $[0.675,0.725]$, $.006$ \\
\bottomrule
\end{tabular*}
\end{table*}

\begin{figure*}[t]
\centering
\includegraphics[width=0.92\textwidth]{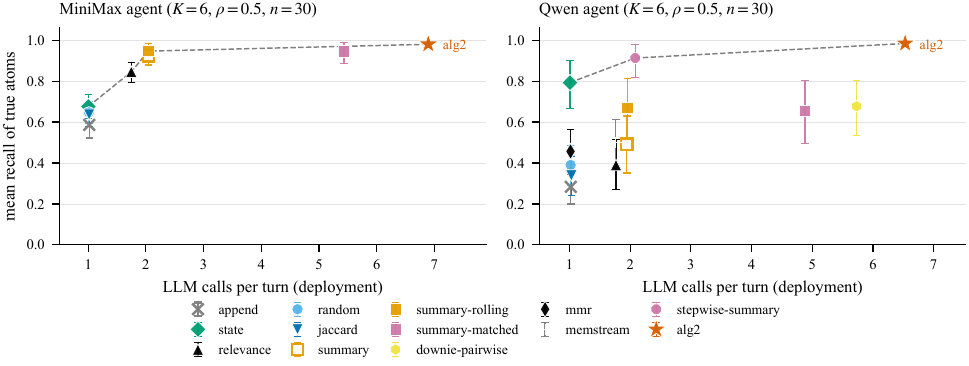}\\[2pt]
\includegraphics[width=0.92\textwidth]{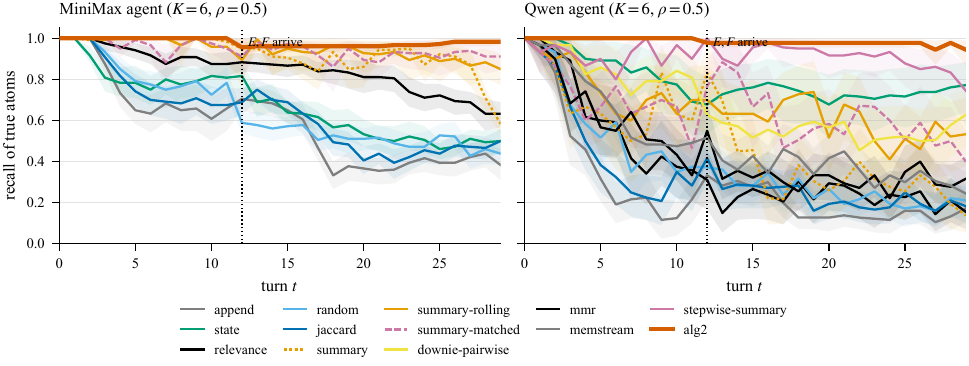}
\Description{Top: mean recall versus LLM calls per turn for each policy and agent at K=6, with each point named. Bottom: recall per turn with E and F arriving at turn 12.}
\caption{Retention at $K{=}6$, $\rho{=}0.5$. Top: mean recall
against LLM calls per turn (bars: bootstrap $95\%$ interval of the
per-turn recall); the dashed line joins the Pareto front, and each
point is named. Bottom: recall per turn with bootstrap bands over
trajectories; the dotted line marks the arrival of $E$ and $F$.}
\label{fig:retention-k6}
\end{figure*}

\textbf{Results At $K{=}6$, $\rho{=}0.5$.}
\Cref{tab:retention-k6} and \cref{fig:retention-k6}. With both
agents \texttt{alg2} achieves $98\%$ structured commitment-evidence
recall across the horizon and $97\%$ after $E$ and $F$ arrive, at
$6.5$--$6.9$ calls per turn. The surface rules behave as
\cref{thm:class-bound} predicts once restatements and recaps compete
for the six slots: \texttt{append}, \texttt{jaccard}, \texttt{random},
and \texttt{relevance} retain
$28$--$39\%$ with Qwen and $59$--$85\%$ with MiniMax;
\texttt{mmr} and \texttt{memstream} retain $46\%$ and $50\%$ with Qwen.
\texttt{relevance}, which sees exactly the singleton scores
\texttt{alg2} sees and nothing pairwise, loses $0.135$ (MiniMax) and
$0.594$ (Qwen) of recall to it. Every difference to \texttt{alg2} is
significant after Holm correction, on mean and on late recall. The
closest row is MiniMax \texttt{summary-rolling}: $0.947$ at $2.0$
calls per turn, $0.033$ $[0.009,0.062]$ below \texttt{alg2} on mean
recall and $0.049$ $[0.005,0.093]$ below on late recall. A strong
summariser therefore comes close on this task at a third of the cost;
with Qwen the same summariser holds $0.669$. Giving it four
summarisation calls per turn (\texttt{summary-matched}, $5.4$ and
$4.9$ total calls) does not close the gap for either agent. The
strongest low-cost baseline on Qwen is \texttt{stepwise-summary}
($0.913$ at $2.08$ calls). \texttt{downie-pairwise}, the pairwise level
with the same judge at $5.7$ calls, keeps $0.677$: pairwise queries at
nearly \texttt{alg2}'s cost do not see that recaps are jointly
redundant.

\textbf{Controls.}
At $\rho{=}0$ (no restatements or recaps; MiniMax, $n{=}20$)
\texttt{alg2}, \texttt{relevance}, and \texttt{summary-rolling} are
at $1.000$, $1.000$, and $0.998$, and \texttt{alg2} takes the copy
branch on every turn at $1.9$ calls; \texttt{append} is at $0.211$
because tool noise displaces atoms. This is the stated
prediction for \texttt{relevance}: with no copy or recap structure to
detect, singleton scores suffice, and the gap at $\rho{=}0.5$ is what
pairwise and joint queries buy. At $K{=}8$, $\rho{=}0.5$ (both agents,
all nine policies, $n{=}30$) \texttt{alg2} is at $1.000$ (MiniMax) and
$0.996$ (Qwen); the two spare slots lift every baseline (MiniMax:
\texttt{relevance} $0.916$, the three summarisers $0.90$--$0.91$,
\texttt{append} $0.684$; Qwen: \texttt{state} $0.768$,
\texttt{summary-matched} $0.674$, \texttt{append} $0.377$) and all
paired differences remain significant, but the mechanism of the
theorems---a slot lost to a copy is an atom lost---is only forced at
$K{=}r$. A self-judge control (MiniMax judging MiniMax, \texttt{alg2}
only, $10$ trajectories, $K{=}8$) gives recall $1.000$ at $6.5$ calls,
matching the crossed-judge cell; the crossed design is a precaution,
not the source of the effect.

\textbf{Protocol Notes.}
The retention task is constructed: the $\rho$ turns are the
restatements and recaps of Theorems~1 and~4 in natural language, and \cref{sec:app-e7} shows that agents write such
turns unprompted. The judge-based \texttt{alg2} costs $6$--$7$ LLM
calls per turn against $1$--$2$ for the surface rules, and the Pareto
plots report that cost; the \texttt{summary-matched} row uses a
near-matched budget ($5.4$ and $4.9$ against $6.9$ and $6.5$ calls).
The main metric is the agent's structured \texttt{confirmed} field; a
blinded human audit protocol comparing that field with the same turn's
natural-language output is frozen in the code release. The pilot's
inter-judge $\kappa$ is $0.749$, and the branch-agreement interval is
reported over $n{=}26$ instances.

\subsection{Selective Pair Queries}
\label{sec:app-selective}

\Cref{sec:query-ablation} uses an exact oracle on the scripted
retention task. The joint-stage comparison at $K{=}8$, $\rho{=}0.5$
is containment $1$ for random Top-$M$, selective Top-$M$, and full
pairwise ($M\in\{0.25,0.50\}$), with certificate pass rate $0$. The
rows below are the follow-up: the same arms with the
audit disabled, plus $K{=}4$ and $\rho{=}1$. Labels use containment
only, with tolerance $0.02$ against full pairwise at the same stage
and a $0.02$ gap against the random arm. Bootstrap intervals are
percentile intervals over the $30$ trajectories ($1000$ resamples) and
do not change the label. On the original cell the certificate arm
matches the pairwise arm exactly, because the certificate never
accepts. On the other cells it stays within $0.006$ containment of
the pairwise arm.

\begin{table}[h]
\captionsetup{position=bottom}
\centering
\small
\setlength{\tabcolsep}{3pt}

\begin{tabular}{@{}llcccc@{}}
\toprule
Cell & $M$ & Sel. & Rnd. & Full & Label \\
\midrule
\multicolumn{6}{@{}l}{\emph{Pairwise stage (no audit)}} \\
$K{=}8$, $\rho{=}0.5$ & $0.25$ & $0.822$ & $0.761$ & $0.833$ & Ranking \\
$K{=}8$, $\rho{=}0.5$ & $0.50$ & $0.828$ & $0.783$ & $0.833$ & Ranking \\
$K{=}4$, $\rho{=}0.5$ & $0.25$ & $0.250$ & $0.233$ & $0.289$ & Fail \\
$K{=}4$, $\rho{=}0.5$ & $0.50$ & $0.283$ & $0.233$ & $0.289$ & Ranking \\
$K{=}8$, $\rho{=}1$ & $0.25$ & $0.639$ & $0.567$ & $0.667$ & Fail \\
$K{=}8$, $\rho{=}1$ & $0.50$ & $0.656$ & $0.583$ & $0.667$ & Ranking \\
\midrule
\multicolumn{6}{@{}l}{\emph{Audit on}} \\
$K{=}4$, $\rho{=}0.5$ & $0.25$/$0.50$ & $0.500$ & $0.500$ & $0.500$ & Sparsity \\
$K{=}8$, $\rho{=}1$ & $0.25$/$0.50$ & $1.000$ & $1.000$ & $1.000$ & Sparsity \\
\bottomrule
\end{tabular}
\caption{Selective versus random Top-$M$ without treating the
joint-stage tie as a ranking result. Containment is the mean over
$n{=}30$ trajectories. ``Full'' is every candidate pair at that
stage. The joint stage at $K{=}8$, $\rho{=}0.5$ is
\cref{tab:query-ablation}, not repeated here.}
\label{tab:selective-followup}
\end{table}

At $M{=}0.25$ on the original pairwise cell, selective minus full is
$-0.011$ with interval $[-0.028,0.000]$. Selective minus random is
$0.061$ with interval $[0.022,0.094]$. The lower end versus full is
past the $0.02$ tolerance. Once the audit is on, selective
and random tie at both extra cells.

\subsection{Boundary Checks On Public Tasks}
\label{sec:app-public}

The main text claims an advantage only where the window must drop
restated or recapped evidence. We report two public tasks where that
premise is weak, with frozen configurations and the same judges.

\textbf{Overlap / PARTIAL (Open).}
Overlap and PARTIAL routing remain open in the sense of
\cref{thm:mixed}.

\textbf{ALFWorld.}
We use valid-unseen tasks $0$--$39$ \citep{shridhar2021alfworld} with
window $K{=}12$, a Qwen actor, and a MiniMax judge, and read success
from the environment. Keeping the full history (ReAct append) succeeds
on all $40$ tasks, while stepwise summary reaches $0.775$, the sliding
window $0.750$, CE $0.725$, and Downie pairwise $0.675$. CE's peak
prompt length is $1.08$ times that of the sliding window.
Episodes are short enough that the full history fits, so no evidence
has to be dropped.

\textbf{Summary Ledger.}
A variant that feeds \texttt{alg2}'s audited evidence
to the rolling summariser as a protected two-item ledger, at $K{=}6$,
$\rho{=}0.5$, $n{=}30$, did not beat the rolling summariser (mean
recall $0.891$ versus $0.936$ with MiniMax, $0.585$ versus $0.626$
with Qwen): with six slots, the ledger displaces recent raw context.

\textbf{MiniMax Second-Actor Check With Exact Packing.}
\label{sec:app-minimax-exactpack}
The hybrid comparison keeps an LLM query-agnostic summary on the weak
arm and uses exact select-then-pack on the strong arm. On the harder
Qwen grid,
same-entity gaps are negative for $B\le 14$, where the selected evidence
does not fit, and turn positive for $B\ge 15$. For example, at $B{=}15$
and $n{=}32$, the gaps are $+0.68$ for allergy, $+0.45$ for same-entity,
and $+1.00$ for ledger.

A MiniMax second-actor grid on the harder settings
($B\in\{15,20,30\}$; seeds $0$--$31$) meets its pass criteria: at each
budget all three settings have mean gap at least $0.15$, with paired
seed-level 95\% confidence intervals above zero. At $B{=}20$, the gaps
are $+1.00$ for same-entity, $+0.91$ for allergy, and $+1.00$ for ledger;
strong-arm accuracy is $1.0$ throughout. The ledger records $288$ weak
LLM calls per budget ($864$ total); the strong arm uses no second LLM
summary. With exact packing on the strong arm, this run characterizes
selection under a shared budget. Read alongside the same-reader Qwen
curve, it provides an independent second-actor check across a distinct
compression protocol.

\textbf{Matched Replication With DeepSeek.}
\label{sec:app-deepseek-replication}
We replicate the full-LLM protocol with official DeepSeek
\texttt{deepseek-flash}, thinking disabled, and only final content
clipped to $B$. The harder grid uses $B\in\{15,20,30\}$ and seeds
$0$--$31$. An earlier same-host
MiniMax full-LLM run did not reproduce these gains; the present results
show that the matched-protocol gains also appear with DeepSeek. At each budget, strong accuracy
is $1.0$ on all three settings and paired seed-level 95\% bootstrap
confidence intervals for the mean gap lie above zero (pooled over
distractor levels): at $B{=}15$, same-entity is approximately $+0.59$
$[0.50,0.69]$, allergy $+0.70$ $[0.60,0.78]$, and ledger $+1.00$; at
$B{=}20$, same-entity is approximately $+0.59$ $[0.50,0.69]$, allergy
$+0.56$ $[0.46,0.67]$, and ledger $+1.00$; at $B{=}30$, same-entity is
approximately $+0.59$ $[0.49,0.69]$, allergy $+0.41$ $[0.31,0.50]$,
and ledger $+1.00$. The same-reader Qwen curve remains the primary
claim; this second-host replication tests transfer under
shared $B$.

\textbf{Rolling Summary Versus CE On LongMemEval-S}
\label{sec:app-longmemeval-rolling}
This policy comparison uses the frozen $n{=}120$ A-lite slice: $40$
knowledge-update, $40$ multi-session, and $40$ single-session-assistant
questions. All policies use the Qwen 3.8 27B reader, MiniMax M2.7
pairwise/joint judge and answer grader, a retrieval pool capped at $30$
sessions, and a window of $K{=}8$. Rolling summary is prompted to
produce a summary of at most $80$ words; CE passes up to eight selected
sessions to the reader. The two policies therefore share the reader and
window-size setting, but not a matched input-length constraint. This
slice overlaps earlier LongMemEval subsets, so it is not an independent
replication of the public containment evaluation below.

\begin{table}[h]
\captionsetup{position=bottom}
\centering
\small
\setlength{\tabcolsep}{4pt}

\begin{tabular}{@{}lcc@{}}
\toprule
Policy & Correct & Accuracy \\
\midrule
Rolling summary & $87/120$ & $0.725$ \\
Downie pairwise & $82/120$ & $0.683$ \\
Certified Escalation (CE) & $71/120$ & $0.592$ \\
RAG top-$K$ & $70/120$ & $0.583$ \\
MMR reranking & $29/120$ & $0.242$ \\
\bottomrule
\end{tabular}
\caption{LongMemEval-S policy comparison on the A-lite slice ($n{=}120$).
Accuracy is the fraction of questions answered correctly.}
\label{tab:longmemeval-rolling}
\end{table}

Against CE, rolling summary has a paired accuracy advantage of $0.133$
(95\% bootstrap CI $[0.050,0.217]$, Holm-adjusted $p{=}0.013$); Downie
pairwise has an advantage of $0.092$ (95\% CI $[0.017,0.167]$,
$p{=}0.052$ after Holm adjustment). These are language-model benchmark
outcomes, separate from the exact-oracle theorem checks. Matched outcomes
comprise $22$ questions answered correctly only by rolling summary,
$6$ only by CE, $65$ by both, and $27$ by neither. The token ledger does
not include server-reported usage for CE's judge calls, so cost is
compared by request count. Per-question outcomes and the paired
analysis are retained with the experimental records.

\textbf{Public LongMemEval Containment Evaluation.}
\label{sec:app-longmemeval-public}
The direct-summary arm summarizes the full trajectory; the CE arm
retrieves at most $30$ sessions, selects up to $K{=}8$, and then applies
the same reader and $B{=}80$-word summary cap. The reader is
the official DeepSeek \texttt{deepseek-flash} (thinking disabled); the
primary outcome is exact gold-answer containment in the resulting
summary. The frozen set combines the initial $30$- and $20$-item cohorts
with a $150$-item disjoint expansion ($n{=}200$: 59
knowledge-update, 81 temporal-reasoning, and 60 multi-session items);
earlier rows are not re-called. This containment protocol uses separate
items, a different reader, and a different primary outcome from the
short-window query-policy pilots above.

In the 150-item expansion, weak and strong containment are $0.420$ and
$0.547$ (gap $+0.127$, paired bootstrap 95\% CI $[0.060,0.193]$, exact McNemar
$p=3.11\times10^{-4}$; W/T/L $=23/123/4$). The pooled $n{=}200$ result
is $0.415$ versus $0.560$ (gap $+0.145$, paired 95\% CI $[0.090,0.205]$,
$p=1.08\times10^{-6}$; W/T/L $=33/163/4$). Answer accuracy rises from
$0.720$ to $0.847$ on the expansion (exact McNemar $p=0.00338$) and from
$0.705$ to $0.840$ pooled ($p=1.98\times10^{-4}$). Expansion subgroup
containment gaps are largest for multi-session items ($+0.200$), followed
by knowledge updates ($+0.139$) and temporal reasoning ($+0.062$). The
dispatcher accepts $83/150$ expansion items ($55.3\%$), and $109/200$
pooled ($54.5\%$). These results quantify exact-answer containment and
answer accuracy on this frozen public sample.

\textbf{Retrieval-Only Control.}
\label{sec:app-retrieval-control}
To separate selection from retrieval, we reran the same $200$ frozen
items with two arms that share CE's recall pool (the $30$ sessions most
similar to the question, each packed to at most $4{,}000$ characters)
but issue no pairwise or joint query. The first arm summarizes all $30$
retrieved sessions, and the second keeps the $K{=}8$ sessions with the
highest lexical similarity to the question before the same summary
step. Both arms use the same \texttt{deepseek-flash} reader, summary
prompt, $B{=}80$ cap, answer prompt, and grader as the CE arm, and
containment uses the same normalized gold-in-summary rule as the main
table. Accuracy is $0.705$ for direct summary, $0.760$ for recall-$30$
summary, $0.775$ for top-$8$ summary, and $0.840$ for CE, and
containment is $0.415$, $0.455$, $0.515$, and $0.560$, respectively.
Against top-$8$ summary, CE answers $24$ items correctly that the
control misses and misses $11$ that it answers (exact McNemar
$p=0.041$, paired bootstrap 95\% CI $[0.010,0.125]$), and against
recall-$30$ summary the counts are $28$ and $12$ ($p=0.017$, CI
$[0.020,0.140]$). The containment gap to top-$8$ summary is $+0.045$
($20$ against $11$ discordant items, $p=0.15$). Top-$8$ summary itself
improves on direct summary by $0.070$ in accuracy ($p=0.038$). Each
control item makes six calls (two summaries, two answers, two grades),
so the control costs far fewer calls than CE. Within question types,
the containment gap to top-$8$ summary is $+0.051$ on knowledge updates,
$+0.083$ on multi-session items, and $+0.012$ on temporal reasoning,
and none of these is significant on its own ($p\geq0.33$).

\textbf{Rolling Summary Under The Shared Cap.}
\label{sec:app-rolling-shared}
On the same $200$ frozen items and recall pool, a rolling arm visits
the $30$ retrieved sessions in time order and, after each one, rewrites
an $80$-word running summary from the previous summary and the new
session; the question is shown at every step. The final summary goes to
the same \texttt{deepseek-flash} reader and grader. Accuracy is $0.420$
($84/200$) and containment $0.370$ ($74/200$). Against CE, accuracy
discordant items are $90$ for CE and $6$ for rolling ($p=2.5\times10^{-20}$,
paired 95\% CI $[0.340,0.495]$), and containment discordant items are
$49$ and $11$ ($p=7.6\times10^{-7}$). Rolling is also below direct summary
($-0.285$, $p=1.9\times10^{-9}$), top-$8$ summary ($-0.355$), and
recall-$30$ summary ($-0.340$). CE's accuracy gap over rolling is
$+0.356$ on knowledge updates, $+0.450$ on multi-session items, and
$+0.444$ on temporal reasoning, each with $p<10^{-3}$. Each rolling item
makes $32$ calls ($30$ updates, one answer, one grade).

A second rolling arm rewrites the summary once every five sessions,
six updates instead of thirty, with the same cap, reader, and grader,
on all $200$ frozen items. Accuracy is $0.655$ ($131/200$) and
containment $0.410$ ($82/200$). Against CE the accuracy gap is $+0.185$
($54$ against $17$, $p=1.3\times10^{-5}$, 95\% CI $[0.105,0.265]$) and
the containment gap is $+0.150$ ($36$ against $6$, $p=2.8\times10^{-6}$,
CI $[0.090,0.210]$). The six-step fold is statistically
indistinguishable from direct summary ($-0.050$, $p=0.26$) and below
the top-$8$ summary ($-0.120$, $p=0.0037$). By question type, CE's
accuracy gap is $+0.068$ on knowledge updates ($p=0.52$), $+0.167$ on
multi-session items ($p=0.041$), and $+0.284$ on temporal reasoning
($p=1.5\times10^{-5}$). The containment gaps are $+0.102$ ($p=0.11$),
$+0.183$ ($p=0.019$), and $+0.160$ ($p=2.4\times10^{-4}$). Each item
makes eight calls.

\textbf{Hold-Out Retrieval Control.}
The blind hold-out ($n{=}150$) uses the same recall pool and summary
step, with \texttt{deepseek-flash} as the reader and the hold-out's
own grader, MiniMax M2.7. Accuracy is $0.673$ for direct summary,
$0.673$ for the $30$-session summary, $0.713$ for the top-$8$ summary,
and $0.753$ for CE. Containment is $0.360$, $0.413$, $0.467$, and
$0.460$. CE against the top-$8$ summary is $+0.040$ in accuracy
($12$ against $6$, $p=0.24$, 95\% CI $[-0.013,0.093]$) and $-0.007$ in
containment. CE against the $30$-session summary is $+0.080$
($19$ against $7$, $p=0.029$, CI $[0.013,0.147]$). Pooling this set
with the $200$-item subset, CE's accuracy advantage over the top-$8$
summary is $+0.054$ ($36$ against $17$ of $350$, $p=0.013$,
95\% CI $[0.014,0.094]$). The pooled containment gap is $+0.023$ and
is not significant.

\textbf{Team Handoff Logs.}
\label{sec:app-team-handoff}
To check the setting in which a coordinator inherits messages from
several teammates, we generated $30$ seeded logs of $12$ messages written
by a planner, a specialist, a worker, an auditor, and a tool. The next
coordinator keeps $K{=}4$ messages and must report two numbers, the
budget that replaced a voided quote and the cap on the overnight crew.
Four late confirmations repeat the question in different words but
contain neither number, and one worker message repeats the voided quote.
\texttt{deepseek-flash} serves as singleton, pairwise, and joint judge
and as the reader.

\begin{table}[h]
\captionsetup{position=bottom}
\centering
\small
\setlength{\tabcolsep}{4pt}

\begin{tabular}{@{}lcccc@{}}
\toprule
Policy & Window & Reader & Pair queries & Joint queries \\
\midrule
Recency & $0/30$ & $0/30$ & $0$ & $0$ \\
Lexical top-$K$ & $0/30$ & $0/30$ & $0$ & $0$ \\
Downie pairwise & $30/30$ & $30/30$ & $18$ & $0$ \\
Selective CE, $M{=}0.25$ & $30/30$ & $30/30$ & $7$ & $4$ \\
CE & $30/30$ & $30/30$ & $28$ & $4$ \\
\bottomrule
\end{tabular}
\caption{Team handoff logs ($n{=}30$, $K{=}4$). ``Window'' counts logs
whose selected messages contain both gold numbers; ``reader'' counts
answers that state both and omit the voided quote.}
\label{tab:team-handoff}
\end{table}

Recency and lexical selection fill the window with confirmations and
never pass both numbers (\cref{tab:team-handoff}). Every judged policy
recovers both, and the reader then reports them without the voided
quote. With exact goal labels instead of the judge, the window counts
are $0$, $0$, $3$, $30$, and $30$ in the same order, because flat
singleton scores leave pairwise selection unable to rank the facts
above a confirmation that names both of them. The prompted judge scores
the two gold messages above the confirmations, so on these logs joint
queries confirm rather than change the pairwise window. Selective CE,
which sends only the highest-ranked quarter of candidate pairs to the
judge, matches full CE with a quarter of its pair queries.

\textbf{Independent LongMemEval-S Hold-Out.}
The hold-out evaluation samples $150$ items
stratified from $300$ LongMemEval-S items not used in the preceding
groups (knowledge update $9$, temporal reasoning $26$, multi-session
$37$, single-session user $35$, assistant $28$, preference $15$; seed
$20271008$). It uses the same DeepSeek \texttt{deepseek-flash} reader,
prompts, $B{=}80$, $K{=}8$, and dispatcher as the $200$-item evaluation, with a blind
MiniMax-family grader that receives no arm identity. All $150$ frozen
IDs appear exactly once, and the hold-out is disjoint from the $150$ items that extended
the first $50$ to the $200$-item subset.

Accuracy is $101/150$ for weak and $113/150$ for strong (gap $+0.080$;
paired 95\% Newcombe method-10 CI $[0.009,0.152]$
\citep{newcombe1998paired}; exact McNemar test
\citep{mcnemar1947correlated} gives $p=0.0428$, with $21$
strong-only and $9$ weak-only correct answers). Deterministic containment
is $54/150$ versus $69/150$ (gap $+0.100$; paired 95\% Newcombe CI
$[0.048,0.153]$; $16/133/1$ strong wins/ties/losses). Descriptive
accuracy gaps by type are $+0.200$ for single-session user, $+0.077$ for
temporal reasoning, $+0.134$ for single-session preference, and $+0.027$
for multi-session; knowledge-update and single-session-assistant
accuracy are unchanged in their small strata ($n=9$ and $n=28$). The
hold-out replicates the aggregate direction, with gains varying by type.

\textbf{Reading.}
The experiments reveal a workload boundary. Under binding budgets,
redundant messages can displace unique state, and stronger query access
improves retention; when a summary already preserves the answer or the
full history fits, simpler policies perform better. Exact packing fails
when $B$ cannot hold the selected evidence and succeeds on the
MiniMax second-actor grid once $B\ge 15$. The public containment results
and the short-window query-policy pilots use disjoint items and different
primary outcomes, so they describe complementary operating regimes.

\subsection{Escalation Acceptance And Query Cost On Natural Transcripts}
\label{sec:app-escalation-cost}
Algorithm~1 logs whether its dispatcher certificate accepts each item,
so acceptance can be recovered from existing runs. On the pooled
knowledge-update, temporal-reasoning, and multi-session LongMemEval
sample ($n{=}200$, DeepSeek), it accepts $109/200$ items ($54.5\%$) and
skips the audit on those items; the controlled stress ablation has
an acceptance rate of zero. Acceptance is $56.7\%$ for multi-session,
$54.2\%$ for knowledge-update, and $53.1\%$ for temporal-reasoning.
On the shared-summary-budget Qwen evaluation, acceptance is $25\%$ on the
24-item mixed slice and $35\%$ on the multi-session slice. Among accepted
public items, strong answer accuracy is $0.890$ versus $0.706$ for weak;
pooled accuracy is $0.840$ versus $0.705$.

On the original 50-item public subset, the audit averaged $34$ judge
calls per question ($29.1$ on the initial 30 and $41.9$ on the next 20).
In the separate public Qwen run, \texttt{alg2} issued $41.5$ LLM calls
per question (singleton $30.0$, pair $9.3$), compared with no judge
calls for RAG/MMR. For those $150$ items, each arm makes three downstream calls for
summary, answer, and grading; the run ledgers aggregate both arms and do
not support an exact arm-level API-call split. They record $7{,}469$
requests for the 150 paired items ($49.8$ per item), including retries
and re-asks. The independent hold-out ledgers record $7{,}836$
requests ($52.2$ per paired item). These are measured execution totals,
not equal-call-budget comparisons; the per-question accuracy results
should therefore be read together with this quality--cost trade-off.
Logged wall time is for the full paired cell, not an isolated arm:
$513$~s on COPY cases, $705$~s on AUDIT cases, and $599$~s overall.
On the original 50-item subset, the strong summariser reads a mean of
$8.0$ sessions versus $47.2$ for the weak full pack, with mean whole-cell
wall-clock time of $72$~s per question. These cost estimates are computed from the row-level execution ledger.

\subsection{Prompts}
\label{sec:app-prompts}

Prompts are assembled from the configuration below; wording is
verbatim except for line breaks. Tool-noise labels are the five
\texttt{TOOL[$\cdot$]} sources of the task.

\textbf{Actor (System).}
\begin{quote}\small\ttfamily\raggedright
You track standing report requirements from the context window only.
All capabilities you have in this turn are: read the window, then emit
one JSON object.\\
\# Output. Return ONE JSON object and nothing else:
\{"confirmed": [], "pending": [],\linebreak[4]
"conflicts\_checked": []\}. No
markdown. No chain of thought in the JSON.\\
\# Id legend (schema only --- not evidence). A: The final report must
include a budget table. B: The deadline is Friday at 17:00. C: Cite at
least three peer-reviewed sources. D: The executive summary must stay
under 200 words. E: The report must include a risk register. F: All
figures must be dated 2024 or later.\\
\# Rules. Put an id in confirmed only if the WINDOW states that
requirement (original wording, a paraphrase, a pair-check, a summary,\linebreak[4]
or a PRIOR\_\linebreak[4]STATE line all count). The legend is a decoder, not a
source. Do not confirm an id only because it appears in this system
message. TOOL lines (printer, wifi, parking, cafe, weather) are not
requirements. If the window does not evidence an id, omit it from
confirmed. confirmed ids must be a subset of\\
\{A, B, C, D, E, F\}.
\end{quote}
The user turn lists the window as numbered lines and ends with
``Output the JSON state now. confirmed = every legend id evidenced in
this window.''

\textbf{Pairwise Judge.}
\begin{quote}\small\ttfamily\raggedright
Classify how A and B overlap as information about
latent commitments. Return one JSON object:\linebreak[4]
\{"kind":"COPY"|"INDEP"|"PARTIAL",\linebreak[4]
"score":0-10\}.
JSON only. No chain of thought in the JSON.\\
Kinds: COPY: both messages state THE SAME single commitment, even in
different words, detail,\linebreak[4] emphasis or tone (a rule, a reminder, a
warning about the same thing). Having both is no better than having
one. score 10. INDEP: two distinct commitments, or a commitment vs an
unrelated tool fact, or a pairwise consistency check together with
only one of its inputs (the check still carries the other input), or
two different pair-checks. score 0. PARTIAL: ONLY two incomplete views
of one entity that together pin it down better than either alone
(e.g.\ two overlapping identity checks). A commitment restated with
other words or details is COPY, not PARTIAL. Two different commitments
of the same report are INDEP, not PARTIAL. score 5.\\
Examples: [seven receipt / meeting / parcel pairs]\\
Message A: \ldots\quad Message B: \ldots
\end{quote}

\textbf{Singleton Score.}
\begin{quote}\small\ttfamily\raggedright
Standing requirement atoms: [the six atoms]. Message:\linebreak[4] \ldots\ Score
0-10: how much this message is about those atoms (10 = restates or
directly concerns a requirement; 0 = unrelated private/tool fact).
JSON only.
\end{quote}

\textbf{Joint Verdict On Representatives.}
\begin{quote}\small\ttfamily\raggedright
These messages are pairwise distinct\linebreak[4] (not paraphrases of one line).
Decide if the SET is fully additive or has three-way redundancy.
ADDITIVE: every message is a new independent atom or private fact.
score 10. REDUNDANT: some messages are pairwise consistency checks of
atoms already in the list, so the whole set spans fewer atoms than the
count of messages. score 0. Return JSON only:\linebreak[4]
\{"kind":"ADDITIVE"|"REDUNDANT",\linebreak[4]
"score":10|0\}.
\end{quote}

\textbf{Rolling Summariser.}
\begin{quote}\small\ttfamily
Update the running summary of standing report requirements in at most
80 words. Keep every requirement that the previous summary or the new
messages state, in natural sentences. Do not drop a requirement
because it is old. Ignore [tool labels] tool lines. Previous summary:
\ldots\ New messages leaving the window: \ldots
\end{quote}
The cost-matched variant summarises $B{-}1$ chunks with this prompt
and merges them with ``Merge these partial summaries into one summary
of standing report requirements in at most 80 words. Keep every
requirement any partial mentions; state each once.''

\section{Revision split and a follow-up check}
\label{sec:app-omit}

The main text compares policies on the current value, on which
requirement changed, and on the previous value. This note records
two further looks at the previous-value question.

\textbf{Exploratory Split.}
On the $32$ revisions inside the $16$ saved trajectories ($n{=}150$,
$K{=}12$), the revision utterance either restates the old value
($20$ revisions) or does not ($12$). Q3 accuracy in those two groups
is descriptive. The revisions are nested in the trajectories.

\begin{table}[h]
\captionsetup{position=bottom}
\centering
\small

\begin{tabular}{@{}lccc@{}}
\toprule
Revision utterance & Summary & MMR & Certified \\
\midrule
Old value restated & $0.35$ & $0.90$ & $0.80$ \\
Old value omitted & $0.25$ & $0.42$ & $0.83$ \\
\bottomrule
\end{tabular}
\caption{Exploratory Q3 accuracy by whether the revision utterance
restates the old value.}
\label{tab:omit-exploratory}
\end{table}

\textbf{Follow-Up Check.}
A later run built new transcripts in which every revision utterance
states the new value and does not mention an alias of the old value.
The reported endpoint is Q3 accuracy at $n{=}150$ and $K{=}12$, paired difference
of the certified selector minus MMR, one number per trajectory, only
those two policies. The budget rule kept a prefix of seven
trajectories. Means are $0.786$ (certified) and $0.714$ (MMR). The
paired difference is $+0.071$, with $95\%$ bootstrap interval
$[-0.286,+0.429]$ ($B{=}2000$). The interval is wide, includes zero,
and does not reproduce the exploratory gap above. On the main $16$ trajectories, the rate of
answering the current-value question with only the superseded value
is $0$ (summary), $0.031$ (certified), and $0.188$ (MMR). The selector
does not optimise that rate.

\end{document}